\documentclass[
  journal=medium,
  manuscript=technical-report,
  year=\the\year,
  volume=0,
]{cup-journal}

\usepackage[T1]{fontenc}
\usepackage{booktabs}
\usepackage{multirow}
\usepackage{graphicx}
\usepackage{microtype}
\usepackage[section]{placeins}
\usepackage{hyperref}
\hypersetup{hidelinks}
\usepackage{tikz}
\usetikzlibrary{arrows.meta, positioning}
\colorlet{tbrowcolor}{white}
\colorlet{tbheadcolor}{white}
\definecolor{aboveref}{HTML}{DDEEDD}
\newcommand{\KenyaMaizeArea}{1.38} %
\newcommand{\KenyaCropArea}{1.78} %
\newcommand{\KenyaPearson}{0.89} %
\newcommand{\KenyaSpearman}{0.80} %
\newcommand{\KenyaPearsonInterval}{0.65 to 0.97} %
\newcommand{\KenyaAreaPearson}{$-0.66$} %
\newcommand{\KenyaWithinTwo}{6} %
\newcommand{\KenyaWorldCerealPearson}{0.73} %
\newcommand{\KenyaWorldCerealInterval}{0.33 to 0.93} %
\newcommand{\KenyaWorldCerealCropPearson}{0.80} %
\newcommand{\KenyaWorldCerealWithinTwo}{9} %
\newcommand{\KenyaWorldCerealGain}{$+0.16$} %
\newcommand{\KenyaWorldCerealGainInterval}{$-0.04$ to $+0.41$} %
\newcommand{\KenyaCountyMaize}{482,025} %
\newcommand{\KfssgCountyMaize}{505,428} %
\newcommand{\KenyaToKfssgRatio}{0.95} %
\newcommand{\KenyaMedianAbsError}{10,622} %
\newcommand{\KenyaMeanAbsError}{14,575} %
\newcommand{\KenyaMedianRelError}{60} %
\newcommand{\KenyaWorldCerealMedianAbsError}{8,391} %
\newcommand{\KenyaWorldCerealMeanAbsError}{17,038} %
\newcommand{\KenyaWorldCerealMedianRelError}{28} %
\newcommand{\KenyaKeptLabels}{2,306} %
\newcommand{\KenyaAbstained}{568} %
\newcommand{\KenyaCost}{2,953} %
\newcommand{\KenyaCostPerLabel}{1.28} %
\newcommand{\KenyaRunModel}{GPT-6 Astra} %

\newcommand{\LeadModel}{GPT-6.2 Astra} %
\newcommand{\LeadEffort}{high} %
\newcommand{\MapRegions}{7} %
\newcommand{\SeedsText}{5 seeds for the baseline and the final configuration, and 3 seeds for every other configuration} %
\newcommand{\StudyModels}{9} %
\newcommand{\StudyRepeatsText}{3 times} %
\newcommand{\StudySites}{887} %
\newcommand{\LucasDeSites}{190} %
\newcommand{\LucasDeClasses}{9} %
\newcommand{\LucasFrSites}{199} %
\newcommand{\LucasFrClasses}{8} %
\newcommand{\LucasEsSites}{273} %
\newcommand{\LucasEsClasses}{11} %
\newcommand{\WorldSites}{225} %
\newcommand{\WorldClasses}{9} %

\newcommand{\CarbonMediumUsdPerLabel}{0.217} %
\newcommand{\ArgonMediumPointsAcc}{0.84} %
\newcommand{\ArgonMediumUsdPerLabel}{0.057} %
\newcommand{\AstraHighPointsAcc}{0.81} %
\newcommand{\AstraHighUsdPerLabel}{0.116} %
\newcommand{\LeadWorldAcc}{0.87} %
\newcommand{\LeadLucasAcc}{0.75} %
\newcommand{\AllHighAcc}{0.79} %
\newcommand{\AllMediumAcc}{0.44} %
\newcommand{\AllLowAcc}{0.33} %
\newcommand{\IowaFixed}{0.94} %
\newcommand{\TagusValleyPriorMap}{0.78} %
\newcommand{\CaliforniaPriorMap}{0.79} %
\newcommand{\IowaPriorMap}{0.02} %
\newcommand{\MarchfeldPriorMap}{0.04} %
\newcommand{\AllRuns}{214} %
\newcommand{\AllUsd}{4,637} %
\newcommand{\AllUsdPerLabel}{0.08} %
\newcommand{\StudyLabelsSaved}{99.0} %
\newcommand{\StudyLabelsSavedLowest}{90.8} %
\newcommand{\MarchfeldLabelAccuracy}{0.70} %
\newcommand{\MeanFinal}{0.73} %
\newcommand{\MeanFixed}{0.45} %
\newcommand{\MeanOracle}{0.81} %
\newcommand{\MeanTools}{0.66} %
\newcommand{\MeanToolsUncertaintyDeltaText}{$+4.7$ points ($+2.8$ to $+6.6$)} %
\newcommand{\TagusValleyLabelAccuracy}{0.78} %
\newcommand{\MemoryNotesPerRun}{97} %
\newcommand{\CarbonMediumPointsAcc}{0.85} %
\newcommand{\OracleTestRegions}{6} %
\newcommand{\OracleTestLabelsFirst}{40} %
\newcommand{\OracleTestLabelsLast}{490} %
\newcommand{\OracleTestGapFirst}{3.7} %
\newcommand{\OracleTestGapLast}{8.9} %
\newcommand{\KansasLabelAccuracy}{0.85} %
\newcommand{\KansasCurveBest}{0.88} %
\newcommand{\KansasCurveBestIteration}{2} %
\newcommand{\KansasFinal}{0.84} %
\newcommand{\FlevolandFinal}{0.76} %
\newcommand{\FinalUsdPerRun}{33} %
\newcommand{\FinalUsdPerRunLow}{15} %
\newcommand{\FinalUsdPerRunHigh}{40} %
\newcommand{\FinalMinutesLow}{27} %
\newcommand{\FinalMinutesHigh}{43} %
\newcommand{\FixedUsdPerRun}{11} %
\newcommand{\FixedMinutes}{10} %
\newcommand{\StudySecondsLow}{15} %
\newcommand{\StudySecondsHigh}{166} %
\newcommand{\AstraHighSeconds}{30} %
\newcommand{\LeadSpainBarleyAcc}{0.36} %
\newcommand{\LeadSpainCommonWheatAcc}{0.41} %
\newcommand{\LeadSpainSunflowerAcc}{0.92} %

\newcommand{\LinzTiles}{150} %
\newcommand{\LinzStratumTiles}{50} %
\newcommand{\LinzRefBuildings}{2,147} %
\newcommand{\LinzSeeds}{3} %
\newcommand{\LinzBoundaryM}{0.6} %
\newcommand{\LinzMaxFOneSeedSd}{0.018} %
\newcommand{\LinzAstraPolis}{0.398} %
\newcommand{\LinzArgonFOne}{0.817} %
\newcommand{\LinzOpusPolis}{0.738} %

\newcommand{\SfChips}{89} %
\newcommand{\SfScoredChips}{88} %
\newcommand{\SfTotalChips}{90} %
\newcommand{\SfExcluded}{\texttt{Paraguay\_34417}} %
\newcommand{\SfUnscored}{\texttt{Ghana\_83483}} %
\newcommand{\SfEvents}{10} %
\newcommand{\SfSeeds}{3} %
\newcommand{\SfMaxIoUSd}{0.020} %
\newcommand{\SfAstraIoU}{0.766} %
\newcommand{\SfAstraWaterLow}{0.518} %
\newcommand{\SfAstraWaterHigh}{0.818} %
\newcommand{\SfAstraPakistan}{0.349} %
\newcommand{\MeanToolsUncertaintyEndDeltaText}{$+1.7$ points ($+0.5$ to $+2.9$)} %
\newcommand{\MeanToolsDiversityEndDeltaText}{$+0.1$ points ($-1.7$ to $+1.8$)} %
\newcommand{\MeanToolsDeltaText}{$+19.1$ points ($+15.0$ to $+23.1$)} %
\newcommand{\UncertaintyRegionsUp}{5} %

\newcommand{\LinzMapBoxKm}{10.08} %
\newcommand{\LinzMapImagedKmSq}{69.6} %
\newcommand{\LinzMapHeldKmSq}{19.6} %
\newcommand{\LinzMapValidTiles}{7,105} %
\newcommand{\LinzMapEligibleTiles}{4,933} %
\newcommand{\LinzMapTilePx}{336} %
\newcommand{\LinzMapCellM}{504} %
\newcommand{\LinzMapHeldCells}{120} %
\newcommand{\LinzMapTotalCells}{400} %
\newcommand{\LinzMapBatchTiles}{20} %
\newcommand{\LinzMapMinSteps}{120} %
\newcommand{\LinzMapPlatDelta}{0.01} %
\newcommand{\LinzMapPlatPatience}{3} %
\newcommand{\LinzMapPlatAreaPct}{2.9\%} %
\newcommand{\LinzMapPlatMeanIoU}{0.794} %
\newcommand{\LinzMapPlatSdIoU}{0.021} %
\newcommand{\LinzMapPlatMeanFOne}{0.885} %
\newcommand{\LinzMapPlatSdFOne}{0.013} %
\newcommand{\LinzMapPlatMeanCost}{\$221} %
\newcommand{\LinzMapPlatSdCost}{\$17} %
\newcommand{\LinzMapPlatTwoZeroThreeRounds}{11} %
\newcommand{\LinzMapPlatTwoZeroThreeAsgn}{220} %
\newcommand{\LinzMapPlatTwoZeroThreeTrn}{213} %
\newcommand{\LinzMapPlatTwoZeroFourRounds}{10} %
\newcommand{\LinzMapPlatTwoZeroFourAsgn}{200} %
\newcommand{\LinzMapPlatTwoZeroFourTrn}{182} %
\newcommand{\LinzMapPlatAgentTileIoU}{0.837} %
\newcommand{\LinzMapPlatAgentTileFOne}{0.911} %
\newcommand{\LinzMapExhCost}{\$7,492} %

\makeatletter
\patchcmd{\@maketitle}{{\volumefont\cup@vol}, }{}{}{}
\makeatother
\title{DIRA: An Agentic Feedback Loop for Earth Mapping}

\author{Akram Zaytar}
\email[Akram Zaytar]{akramzaytar@microsoft.com}
\author{Nils Lehmann}
\author{Caleb Robinson}
\author{Rohan Sawahn}
\author{Gilles Q. Hacheme}
\author{Andres Hernandez}
\affiliation{Microsoft AI for Good Research Lab}

\author{Josef Wagner}
\affiliation{ICube Laboratory, University of Strasbourg}

\author{Girmaw A. Tadesse}
\author{Anthony Ortiz}
\author{Rahul Dodhia}
\author{Inbal Becker-Reshef}
\author{Juan M. Lavista Ferres}
\affiliation{Microsoft AI for Good Research Lab}

\begin{document}
\maketitle

\begin{abstract}
Earth observation (EO) archives are growing rapidly, but curated reference labels remain scarce, expensive to create, and geographically concentrated. This limits the development of data-driven maps for applications like agriculture, urban planning, and disaster response. Recent vision-language models (VLMs) show strong visual reasoning on general computer vision tasks, yet applying them to EO mapping workflows requires complex coordination of observations across resolutions, dates, and sensors. We present Distributed Imagery Reasoning Agents (DIRA), an open-source harness that coordinates parallel VLM agents to annotate EO imagery in an active-learning loop. Agent annotations create a training set for a mapping model whose predictions guide subsequent labeling rounds, without human feedback or access to evaluation labels. Frontier VLMs produce accurate point and polygon annotations across standalone crop, land-cover, floodwater, and building benchmarks, and their stated confidence tracks empirical accuracy. In the mapping loop across seven crop and building regions, interactive imagery tools, prior-year labels, and uncertainty sampling raise mean held-out map quality from \MeanFixed{} under single-image prompting to \MeanFinal{} (compared with \MeanOracle{} for classifiers trained on reference labels at the same locations).
In Lower Hutt, New Zealand, a segmentation network trained on agent outlines from \LinzMapPlatAreaPct{} of the city is within five IoU points of the agents' own roof outlines (\LinzMapPlatMeanIoU{} versus \LinzMapPlatAgentTileIoU{}) at 3\% of the cost of labeling every tile.
Across Kenya, a 2026 long-rains maize map trained on agent labels and EO embeddings matches official county planted-area reports more closely than the 2021 WorldCereal map ($r = \KenyaPearson{}$ versus $r = \KenyaWorldCerealPearson{}$).
DIRA supports rapid, low-cost mapping in regions and seasons where curated training data are unavailable.
The code is available at \url{https://github.com/microsoft/DIRA}.
\end{abstract}

\section{Introduction}
Earth observation (EO) imagery records valuable information on environmental changes to support data-driven decision-making in areas such as agriculture, urban planning, and conservation~\citep{brown2022dynamicworld,vantricht2023worldcereal}. Over the past decades, the amount of available imagery has grown immensely. For example, NASA's Earth Observing System Data and Information System alone reports an archive of 225.7~petabytes and mean growth of 174~terabytes per day for fiscal year 2026~\citep{nasa2026eosdis}. While machine learning models help us condense the multi-petabyte EO data into thematic maps for stakeholders to derive insights from (e.g., where to distribute aid after an earthquake or how to design a sample for area estimation), they require reliable reference labels for training and evaluation. Obtaining labels through field surveys or manual photo interpretation requires substantial labor, funding, and time, as well as domain expertise and careful quality control~\citep{kerner2020rapid,nakalembe2023aieo}.

Moreover, the availability of labels is distributed unevenly around the globe, with a majority of labeling campaigns being concentrated in well-resourced regions, resulting in stark geographical biases. In studies that map crops, buildings, or ecological variables, reference data are often concentrated in Europe and North America, leaving large parts of the Global South underrepresented~\citep{boogaard2023building,herfort2023spatio,meyer2022machine}. Across roughly 300 studied EO datasets with location metadata, \citet{schmitt2023there} find that 21\% cover only Europe and 18\% only North America, compared with 5\% for Africa alone and 4\% for South America alone, which limits the spatial generalization and reliable application of machine learning models to underrepresented regions~\citep{koh2021wilds}.

\begin{figure}[t]
\centering
\includegraphics[width=\textwidth]{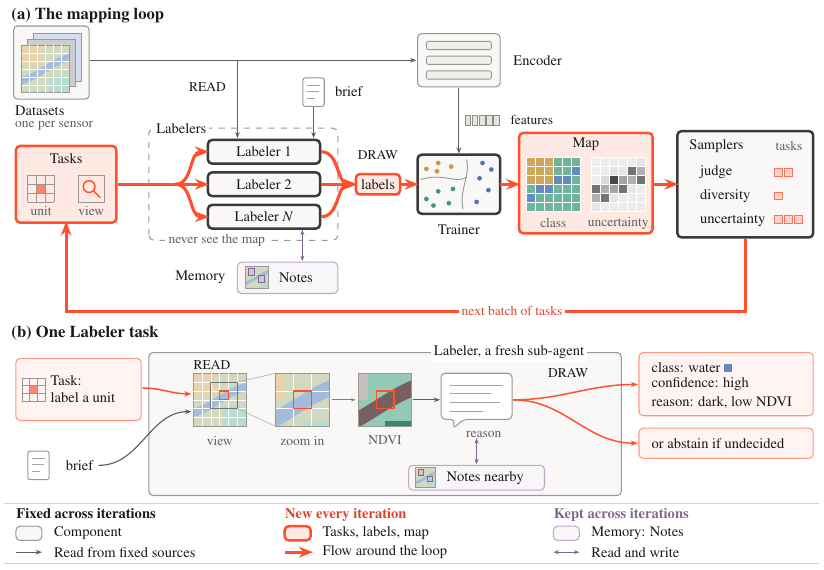}
\caption{
(a) \textbf{Datasets} supply imagery to parallel \textbf{Labelers} (via \texttt{READ}) and to the \textbf{Encoder}, which extracts training features.
Labelers use the \texttt{DRAW} tool to save annotations with a class label.
The \textbf{Trainer} learns a map from the Encoder's features and agent labels.
\textbf{Samplers} then propose the next batch of unit or view labeling tasks.
(b) A Labeler VLM receives the brief and task description, uses \texttt{READ} to fetch imagery and indices, optionally checks nearby \textbf{Memory} notes, and saves a label with \texttt{DRAW} (or abstains when allowed).}
\label{fig:loop_and_task_visualization}
\end{figure}

Scaling mapping applications, particularly to areas and tasks that are poorly represented in current labeled datasets, requires improving two labor-intensive parts of mapping workflows: annotating imagery and validating maps to guide further labeling. Because both steps rely on visual inspection across many locations, VLM agents offer a promising approach to scale these workflows. Similar approaches have already proven effective in natural language processing and computer vision, where models generate and verify training annotations at a fraction of manual cost~\citep{wang2021gpt3,gilardi2023chatgpt,kirillov2023segment,carion2026sam3}. Early work in Earth observation points in a similar direction, showing that VLM-generated labels on street-view and satellite imagery can train competitive downstream classifiers or be used to triage uncertain sites to reduce manual annotation effort~\citep{laguartasoler2024streetview,beck2025satellite}. In parallel, recent geospatial agent frameworks pair language-model reasoning with imagery and analysis tools to solve natural-language tasks~\citep{li2023autonomousgis,singh2024geollmengine,zhang2024geoagent,liu2024changeagent,feng2026earthagent} and outline core primitives for building them~\citep{zaytar2026geoaiagencyprimitives}.

Turning these capabilities into scalable regional mapping workflows requires unifying agentic labeling with models that can extrapolate from sparse annotations, including lightweight classifiers trained on embeddings generated from pretrained EO models~\citep{herzog2025olmoearth,feng2025tessera,brown2025alphaearth,breiman2001random}, inside an active-learning feedback loop that uses intermediate maps to guide subsequent rounds of labeling~\citep{settles2009active,tuia2011active,robinson2020human}. 

We present Distributed Imagery Reasoning Agents (DIRA), an open-source harness for standalone EO imagery labeling and autonomous mapping loops. DIRA equips parallel VLM agents with a \texttt{READ} tool to pan, zoom, and fetch imagery across sensors, dates, and bands on demand, and a \texttt{DRAW} tool to save georeferenced annotations, while coordinating labeling, model training, and active sampling across user-specified components. In turn, DIRA opens up various applications in label-scarce and time-critical settings, such as rapid disaster response and seasonal agricultural mapping. It also opens up research questions for the community. We make four contributions:

\begin{itemize}
    \item We present DIRA (Figure~\ref{fig:loop_and_task_visualization}), a modular agentic loop for Earth mapping that separates labeling, prediction, and feedback (Section~\ref{sec:dira}).
    \item We evaluate \StudyModels{} VLMs across multiple reasoning efforts on point labeling (LUCAS crops and Dynamic World land cover) and 7 VLMs on direct polygon delineation (Sen1Floods11 floods and LINZ buildings), measuring label accuracy, confidence calibration, outline quality, and cost (Section~\ref{sec:label-results}; Table~\ref{tab:labels}).
    \item We run staged ablations across \MapRegions{} continuous crop and building mapping regions to isolate the value of imagery tools, active samplers, and memory, and scale building mapping across an entire city (Section~\ref{sec:map-results}; Supplementary Table~\ref{tab:steps}).
    \item We demonstrate DIRA at operational scale by mapping 2026 long-rains maize across Kenya and comparing the map with official county statistics (Section~\ref{sec:kenya}; Figure~\ref{fig:kenya}).
\end{itemize}

\section{DIRA}
\label{sec:dira}

DIRA is an agentic feedback loop built around five components: \textbf{Datasets}, \textbf{Labelers}, an \textbf{Encoder}, a \textbf{Trainer}, and \textbf{Samplers} (Figure~\ref{fig:loop_and_task_visualization}).
At the start of each iteration, \textbf{Samplers} create a batch of labeling tasks for the VLM agent \textbf{Labelers} that are spawned in parallel, isolated sessions with identical instructions (Figure~\ref{fig:loop_and_task_visualization}b).
DIRA serves \textit{tools} to agents over the Model Context Protocol (MCP) such that they can interact with the geospatial data and other system components. To keep labels consistent across sessions, every Labeler receives the same written brief describing the target classes and their visual cues, such as local crop calendars or rules for separating adjacent buildings.

Because Earth observation tasks vary widely in spatial scale, seasonal dynamics, and sensor modalities, DIRA provides flexible interactive access to the underlying observations through a \textbf{Dataset} and the \texttt{READ} tool so that agents can query and reason over the data as they see fit.
Specifically, a Labeler calls \texttt{READ} to pan, zoom in for detail, zoom out for context, or inspect other dates, spectral bands, and indices. The implementation of the \texttt{READ} tool returns and renders a \textit{View} object that resolves geometries between pixel coordinates and georeferenced coordinates. Since recent VLMs are trained to point at pixels in images, the \textbf{Labeler} works only on the pixel coordinates of its current view. DIRA then translates between the pixels in a view and the coordinate reference system of the \textbf{Dataset} and reads the imagery overview for the requested zoom level. In addition to rendering imagery for a number of dates, the \texttt{READ} tool also exposes the interface to read a coordinate's pixel time series for arbitrary computed indices (see Supplementary Section~\ref{sec:supp-read-write}).

To record annotations, the Labeler calls the \texttt{DRAW} tool to save a georeferenced annotation, its confidence level (low, medium, or high), and a short justification together in a GeoParquet file, either once it finishes inspecting a site or iteratively across views while tracing multiple objects (Supplementary Section~\ref{sec:supp-read-write}).
DIRA can also be configured such that Labelers can read and write to a shared \textbf{Memory} of georeferenced notes that record recurring patterns for later iterations.

Once a batch of labeling tasks completes, DIRA updates the map from the accumulated annotations through its \textbf{Encoder} and \textbf{Trainer} components. These two components can be configured flexibly depending on the setup: an \textbf{Encoder} can supply fixed representations, either computed from the imagery or loaded from precomputed georeferenced embeddings, for the \textbf{Trainer} to fit a lightweight model. Alternatively, the separate encoder can be skipped and a model such as a U-Net may be trained directly from raw imagery and annotations. In both pathways, the output model is then used to produce a map for the region of interest.

\textbf{Samplers} use the predicted map, imagery, and labels to propose the next batch of tasks. DIRA supports combining multiple Samplers to target different error modes: for example, an Uncertainty Sampler queries areas where the Trainer is unsure, a Diversity Sampler spreads labels across under-sampled feature clusters, and a VLM \emph{Judge} visually reviews the map beside the imagery to flag apparent errors.

Because each component in DIRA is modular, practitioners can plug in custom datasets, pretrained embeddings, mapping models, and sampling heuristics while also controlling parallelism, iteration limits, and budget or stability stopping rules.

\section{Experimental Design}

\begin{figure}[t]
\centering
\includegraphics[width=\textwidth]{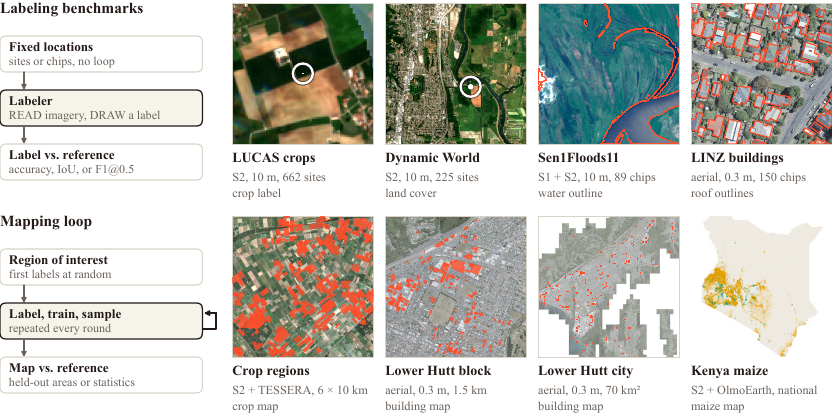}
\caption{Overview of the two evaluation settings, with one example from each benchmark.
Top: labeling benchmarks score single labels at fixed locations against reference data (150 $128~\mathrm{m}$ tiles on LINZ).
Bottom: mapping benchmarks run the iterative loop over six $10~\mathrm{km} \times 10~\mathrm{km}$ crop regions, a $1.5~\mathrm{km}$ building block, and the full $69.6~\mathrm{km}^2$ city of Lower Hutt, scoring held-out areas or comparing against county statistics in Kenya.}
\label{fig:experiments}
\end{figure}

We evaluate DIRA in two settings summarized in Figure~\ref{fig:experiments} and Supplementary Table~\ref{tab:cases}: standalone labeling of fixed locations against human-verified references, and iterative regional mapping measuring how \texttt{READ}, \texttt{DRAW}, samplers, and shared memory contribute to map quality.

\subsection{Datasets}

\subsubsection{Labeling Benchmarks}

We evaluate DIRA Labelers on four human-verified benchmarks spanning point classification and polygon delineation (Figure~\ref{fig:experiments}, top; Supplementary Section~\ref{sec:supp-labels}).

For point-level crop labeling, we use the Copernicus module of the 2022 EU Land Use and Coverage Area Frame Survey (LUCAS; following the harmonized survey protocol of~\citealt{dandrimont2020harmonised}), where field surveyors record crop types in situ along with each point's covered extent.
We sample up to 25 locations per crop across Germany, France, and Spain and pair them with 14-day Sentinel-2 surface-reflectance medoid composites.
For land cover, we sample Dynamic World tiles~\citep{brown2022dynamicworld} only at pixels where all three independent experts agree, which excludes some edge cases in favor of a higher-confidence reference.

For polygon delineation, we use the expert-verified test split of Sen1Floods11~\citep{bonafilia2020sen1floods11}, pairing Sentinel-1 SAR (VV and VH backscatter) with 13-band Sentinel-2 imagery across \SfChips{} dispatched chips, of which \SfScoredChips{} contain determinate reference labels for scoring (Supplementary Section~\ref{sec:supp-sen1floods11}).
For urban buildings, we pair the 2021 Lower Hutt, New Zealand, aerial survey~\citep{linzimagery} (downsampled from $0.075~\mathrm{m}$ to $0.3~\mathrm{m}$) with official Land Information New Zealand (LINZ) building outlines~\citep{linzoutlines} across \LinzTiles{} tiles split evenly among sparse, medium, and dense urban areas.

\subsubsection{Mapping Benchmarks}
We evaluate the mapping loop across \MapRegions{} continuous ablation regions, a citywide building campaign, and a national crop case study (Figure~\ref{fig:experiments}, bottom; Supplementary Section~\ref{sec:supp-protocol}).
For European crops, we use 2025 farmer parcel declarations from Europe-LAND standardized under EuroCrops~\citep{schneider2023eurocrops} in three $10~\mathrm{km} \times 10~\mathrm{km}$ regions spanning contrasting landscapes: large, regular fields in Flevoland (Netherlands), mixed cropland in Marchfeld (Austria), and fragmented parcels in the Tagus valley (Portugal).
In each box, we merge minor crops below 2\% of declared area into \emph{other} and score only within declared parcels.

For US crops, we map three $100~\mathrm{km}^2$ boxes against the 2025 USDA Cropland Data Layer (CDL)~\citep{boryan2011cdl} over Dallas County (Iowa), McPherson County (Kansas), and Kern County (California).
Unlike the European farmer declarations, the CDL is itself a modeled map product, so scores in the US regions measure agreement with that reference map.
All six crop regions pair biweekly Sentinel-2 composites in 500~m tiles with precomputed 128-dimensional 2025 TESSERA embeddings~\citep{feng2025tessera}.

For urban buildings, we use the 2021 Lower Hutt aerial imagery and LINZ footprints in two areas: a $1.5~\mathrm{km} \times 1.5~\mathrm{km}$ block of $504~\mathrm{m}$ tiles for the staged ablations, and the full $\LinzMapImagedKmSq~\mathrm{km}^2$ city (Supplementary Section~\ref{sec:supp-linz}). For the ablation block, each $0.3~\mathrm{m}$ pixel is represented by the RGB values of its surrounding $5 \times 5$ pixel window so the same lightweight tabular Trainer can classify pixels as \emph{building} or \emph{not building}, whereas the citywide run trains a U-Net directly on the aerial imagery.

Finally, an operational case study maps 2026 long-rains maize across Kenya from nine monthly Sentinel-2 mosaics and \texttt{OlmoEarth-v1\_2-Tiny} embeddings~\citep{herzog2025olmoearth}, compared against official county planted-area reports (Section~\ref{sec:kenya}).

\subsection{Protocol}
\subsubsection{Labeling and Mapping}
Across the labeling benchmarks and regional mapping campaigns (Figure~\ref{fig:experiments}), we disable web access for Labelers and Samplers so that agents rely only on the provided imagery, the task brief, and the VLM's own internal knowledge. To keep briefs consistent and prevent reference leakage, a separate briefing agent (Claude Opus~5.5 at \texttt{high} reasoning effort) generates each benchmark brief before the campaign from a configuration specifying the task, region, period, imagery, and classes. For crop briefs, this agent may consult public agronomic sources online with all reference-dataset domains blocked, whereas for land cover, buildings, and floodwater it writes without web access (Supplementary Section~\ref{sec:supp-protocol}).

In the \textbf{labeling} benchmarks, DIRA dispatches fixed locations directly to parallel Labelers without an Encoder, Trainer, Sampler, or Memory, and each Labeler inspects the imagery with \texttt{READ} before saving a point or polygon record with \texttt{DRAW}.

In \textbf{mapping} ablations, DIRA runs for 9 iterations with 12 parallel Labelers using \LeadModel{} at \texttt{\LeadEffort} effort across \SeedsText{}, sharing initial random locations within each seed. After each iteration, an XGBoost Trainer (200 trees, depth 6, learning rate 0.1)~\citep{chen2016xgboost} fits all accumulated labels weighted by stated confidence (1.0 for high, 0.6 for medium, 0.3 for low) and predicts class probabilities and uncertainty (one minus the top class probability) across the region.

For citywide Lower Hutt mapping, each round dispatches \LinzMapBatchTiles{} parallel GPT-6.2 Astra Labelers in \texttt{DRAW} mode to trace visible roofs. Using all tiles reviewed so far, the Trainer then fits a U-Net~\citep{ronneberger2015unet} with a MobileNetV3-Large encoder~\citep{howard2019mobilenetv3} from \texttt{timm}~\citep{wightman2019timm} to generate an updated citywide building probability map, which the Sampler uses to pick the next batch of uncertain, spatially dispersed tiles. Without reference outlines to decide when to halt, a run stops once foreground building IoU between consecutive maps on unlabeled tiles changes by less than \LinzMapPlatDelta{} for \LinzMapPlatPatience{} consecutive rounds.

\subsubsection{Evaluated Models and Reference Baselines}
For standalone point labeling, we compare \StudyModels{} VLMs spanning three model families: Claude~5.5 (Haiku, Sonnet, Opus), GPT-6 (Luna) and GPT-6.2 (Sol, Astra), and Gemini~4 (Argon, Carbon, Neon). Evaluating Claude and GPT across \texttt{low}, \texttt{medium}, and \texttt{high} reasoning effort and Gemini at \texttt{low} and \texttt{medium} effort yields 24 model configurations, each run \StudyRepeatsText{} in independent sessions across all \StudySites{} locations. On the more token-intensive polygon-labeling benchmarks, we evaluate 7 VLMs at \texttt{high} reasoning effort across \LinzSeeds{} independent seeds over all \LinzTiles{} LINZ tiles and \SfChips{} dispatched Sen1Floods11 chips (\SfScoredChips{} scored).

For the \MapRegions{} regional mapping ablations, we benchmark each final DIRA map against a matched-location \textbf{Oracle} baseline that fits the same XGBoost Trainer on the same features while replacing agent annotations with reference labels at the exact locations visited during the run, isolating VLM label noise from feature and sampling limits. In the crop mapping regions, we additionally compare against a prior-year persistence baseline that predicts the previous season's reference label directly.

\subsubsection{Scoring Protocols and Metrics}
On the point-labeling benchmarks, we compute macro-averaged accuracy by averaging first across classes within each dataset, then across the three LUCAS country subsets, and finally equally across LUCAS and Dynamic World. Alongside accuracy, we track calibration across the confidence levels reported by the agents, as well as cost at API list prices and median latency per generated label. On the polygon-labeling benchmarks, we evaluate LINZ building footprints under the COCO segmentation protocol~\citep{lin2014coco} with predictions ranked by stated confidence, reporting $\mathrm{AP}_{50}$, $\mathrm{AP}_{75}$, overall COCO $\mathrm{AP}$ (IoU 0.50--0.95), matched object F1 at 0.5 IoU, Boundary IoU~\citep{cheng2021boundary} within a $0.6~\mathrm{m}$ perimeter band, and PoLiS vertex-to-boundary distance~\citep{avbelj2015metric}. For Sen1Floods11, we rasterize predicted water polygons onto each chip's $10~\mathrm{m}$ grid and report pixel-level precision, recall, F1, pooled water IoU across all valid pixels, and mean per-chip IoU across the \SfScoredChips{} scored chips.

Across all crop evaluations (LUCAS, EuroCrops, and CDL), Labelers choose from the full regional class list (including \emph{other} in the crop mapping regions), while scoring focuses on major crops accounting for at least 3\% of regional cropped area in official statistics (Supplementary Section~\ref{sec:supp-protocol}). For the crop maps, we group minor crops into \emph{other}. Predicting a scored crop at a location labeled \emph{other} in the reference counts as a false positive for that crop. For each mapping region, we hold out approximately 30\% of spatial tiles as a fixed test split with every class represented: 120 of 400 tiles (30\%, $500~\mathrm{m}$ on a side) in crop regions, 3 of 9 tiles (33\%, $504~\mathrm{m}$) in the building ablation, and \LinzMapHeldCells{} of \LinzMapTotalCells{} grid cells (30\%, $504~\mathrm{m}$) in citywide Lower Hutt (Supplementary Figure~\ref{fig:splits}).
Samplers never select locations in held-out areas; in the staged ablations, the Trainer masks out any pixels inside held-out tiles when a \texttt{DRAW} polygon crosses a tile boundary, and in citywide Lower Hutt each task is confined to a single $100.8~\mathrm{m}$ training tile outside the held-out cells.
Because these tile grids are regular rather than aligned to field or property boundaries, individual agricultural parcels and roofs along grid edges can span adjacent training and held-out tiles.
Held-out areas are scored by macro-F1 over the major crop classes and by pixel IoU for buildings. For standalone labeling benchmarks, we report 95\% bootstrap intervals over sites, tiles, or chips, except in the confidence-calibration plot, where we report 95\% Wilson intervals. For regional mapping scores and seed-paired ablation scores, we report 95\% $t$-intervals across seeds (and across-seed standard deviations for the three-seed citywide Lower Hutt campaign).

\subsubsection{Ablations}
To isolate the contribution of individual loop components, we run a three-step staged ablation across all \MapRegions{} mapping regions (Table~\ref{tab:components}), starting from a \textbf{Fixed prompt} baseline that shows each Labeler a single static view of its location and records one point label without \texttt{READ}. At each step, we add each candidate component individually to the previous step's configuration. Components that improve the 9-iteration mean held-out score across all regions by at least 1.0~point are retained and combined to form the starting configuration for the subsequent step. Because \texttt{DRAW} lets Labelers outline multiple fields or buildings per view whereas \textbf{Fixed prompt} records one point per task, we also compare configurations at a matched 100-label budget, defined as the first iteration reaching at least 100 saved point or polygon annotations to roughly match the 108 points collected by \textbf{Fixed prompt} over 9 iterations. We report the resulting per-component changes and step scores in Figure~\ref{fig:ablation-ladder} and Supplementary Table~\ref{tab:steps}.

\begin{table}[htbp]
\centering
\footnotesize
\begin{tabular}{@{}llp{0.62\textwidth}@{}}
\toprule
Step & Component & What it adds \\
\midrule
Baseline & Fixed prompt & Each Labeler gets the brief and one true-color image of its location (500~m across at 12 dates for crops; 64~m across for buildings) and labels the location with a point. \\
\midrule
1: Tools & \texttt{READ} & Labelers read the imagery at any place and size, in any band or index, and on any date for crops. They still label only their location. \\
 & \texttt{DRAW} & Labelers outline the field or building at their location, and any other field or building in view whose class they are sure of; every unit inside a polygon gets its label. \\
 & Last year & Labelers can look up last year's reference label at any place, with no imagery of last season (crop regions only). \\
\midrule
2: Samplers & Uncertainty & Picks the views where the map's total uncertainty is highest, and starts each Labeler at the place in its view where the map is most certain. \\
 & Diversity & Clusters the Encoder's features, with more clusters as labels arrive, and picks the centers of the clusters with the fewest labels. \\
 & Judge & A VLM reviews 4 random map-and-imagery views every third iteration and posts up to 3 tasks, each with a hint about where they think the map looks wrong. \\
\midrule
3: Memory & Notes & Labelers can leave notes tied to places for later Labelers. \\
\bottomrule
\end{tabular}
\caption{The different components of our ablations organized by step (Table~\ref{tab:steps}). Each component is tested alone against the configuration of the step before.}
\label{tab:components}
\end{table}

\section{Results}
We first evaluate standalone VLM labelers on point classification and polygon delineation to compare accuracy, confidence calibration, and API cost across models (Section~\ref{sec:label-results}). Building on these benchmarks, we then test the full DIRA mapping loop through staged ablations across \MapRegions{} regions and a citywide building campaign in Lower Hutt (Section~\ref{sec:map-results}). Finally, we apply the loop at national scale to map 2026 long-rains maize across Kenya and compare the resulting county areas with official statistics (Section~\ref{sec:kenya}).

\subsection{Labeling Benchmarks}
\label{sec:label-results}

\begin{figure}[t]
\centering
\includegraphics[width=0.66\textwidth]{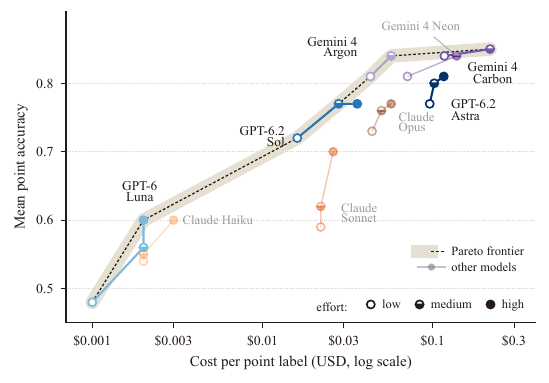}
\caption{Mean point-labeling accuracy against API cost per label across all 24 model configurations (macro-averaged over LUCAS and Dynamic World).
Each line connects the reasoning-effort settings tested for one model; Gemini models were tested only at \texttt{low} and \texttt{medium} effort. The shaded band traces the cost--accuracy Pareto frontier; off-frontier models are faded except \LeadModel{}.
The 95\% bootstrap interval half-widths are approximately 0.02--0.03.}
\label{fig:point-pareto}
\end{figure}

\subsubsection{Point Labeling}
On the point-labeling benchmarks, the Gemini~4 family achieves the highest overall accuracy (Figure~\ref{fig:point-pareto}, Table~\ref{tab:labels}, and Supplementary Table~\ref{tab:labels_model}). Gemini~4 Carbon at \texttt{medium} reasoning effort reaches a mean accuracy of \CarbonMediumPointsAcc{}, and Gemini~4 Argon nearly matches it at \ArgonMediumPointsAcc{} for about a quarter of the cost (\$\ArgonMediumUsdPerLabel{} versus \$\CarbonMediumUsdPerLabel{} per label). Along the cost--accuracy frontier in Figure~\ref{fig:point-pareto}, GPT-6 Luna leads below \$0.003 per label, Claude Haiku~5.5 briefly leads around \$0.003, GPT-6.2 Sol leads from \$0.016 to \$0.036, and Gemini~4 leads above \$0.04. Within the Claude and GPT families, moving to a larger model generally brings larger accuracy gains than increasing reasoning effort, whereas on the largest models across all three families higher effort mostly adds cost. Median latency across all 24 configurations ranges from \StudySecondsLow{} to \StudySecondsHigh{}~seconds per label, while \LeadModel{} at \texttt{\LeadEffort} effort, which we use in the mapping experiments below, reaches \AstraHighPointsAcc{} accuracy at a mean cost of \$\AstraHighUsdPerLabel{} per label and a median latency of \AstraHighSeconds{}~seconds.

\begin{table}[t]
\centering
\scriptsize
\setlength{\tabcolsep}{2.6pt}
\begin{tabular}{@{}llrrrrrrrrrrr@{}}
\toprule
& \multicolumn{5}{c}{Point labels} & \multicolumn{3}{c}{Sen1Floods11 water} & \multicolumn{4}{c}{LINZ buildings} \\
\cmidrule(lr){2-6} \cmidrule(lr){7-9} \cmidrule(l){10-13}
Model & Effort & LUCAS & DW & Mean & \$/label & IoU & Prec. & Rec. & F1@0.5 & Prec. & Rec. & Bound. IoU \\
\midrule
Claude Haiku 5.5 & high & 0.49$_{\pm.04}$ & 0.72$_{\pm.04}$ & 0.60$_{\pm.03}$ & 0.003 & 0.498 & 0.862 & 0.542 & 0.674 & 0.686 & 0.662 & 0.217 \\
Claude Sonnet 5.5 & high & 0.61$_{\pm.04}$ & 0.78$_{\pm.04}$ & 0.70$_{\pm.03}$ & 0.026 & 0.535 & 0.806 & 0.614 & 0.757 & 0.753 & 0.762 & 0.213 \\
Claude Opus 5.5 & high & 0.72$_{\pm.04}$ & 0.81$_{\pm.04}$ & 0.77$_{\pm.03}$ & 0.057 & 0.655 & 0.839 & 0.749 & 0.769 & 0.700 & 0.854 & 0.278 \\
\addlinespace
GPT-6 Luna & high & 0.49$_{\pm.04}$ & 0.70$_{\pm.04}$ & 0.60$_{\pm.03}$ & 0.002 & 0.440 & 0.781 & 0.502 & 0.471 & 0.467 & 0.476 & 0.146 \\
GPT-6.2 Sol & high & 0.68$_{\pm.04}$ & 0.87$_{\pm.04}$ & 0.77$_{\pm.03}$ & 0.036 & 0.720 & \textbf{0.912} & 0.773 & 0.816 & 0.748 & 0.899 & 0.451 \\
GPT-6.2 Astra & high & 0.75$_{\pm.04}$ & 0.87$_{\pm.04}$ & 0.81$_{\pm.03}$ & 0.116 & \textbf{0.766} & 0.905 & \textbf{0.833} & 0.814 & 0.739 & \textbf{0.905} & \textbf{0.491} \\
\addlinespace
Gemini 4 Argon & medium & 0.79$_{\pm.03}$ & \textbf{0.90}$_{\pm.04}$ & 0.84$_{\pm.02}$ & 0.057 & 0.672 & 0.881 & 0.739 & \textbf{0.817} & \textbf{0.762} & 0.880 & 0.431 \\
Gemini 4 Carbon & medium & \textbf{0.80}$_{\pm.03}$ & \textbf{0.90}$_{\pm.03}$ & \textbf{0.85}$_{\pm.02}$ & 0.217 & -- & -- & -- & -- & -- & -- & -- \\
Gemini 4 Neon & medium & \textbf{0.80}$_{\pm.03}$ & 0.87$_{\pm.04}$ & 0.84$_{\pm.03}$ & 0.138 & -- & -- & -- & -- & -- & -- & -- \\
\bottomrule
\end{tabular}
\caption{Labeling performance across all 4 benchmarks.
Point columns show each model's best reasoning effort (all efforts in Supplementary Table~\ref{tab:labels_model}) with 95 percent bootstrap half-widths as subscripts.
Polygon columns show 3-seed means at \texttt{high} effort (between-seed SD $\le 0.025$; intervals and extra metrics in Supplementary Tables~\ref{tab:sen1floods11-water-supp} and~\ref{tab:linz-buildings-supp}).
Bold marks the best value per column.}
\label{tab:labels}
\end{table}

Comparing the two point-labeling tasks, models consistently score higher on Dynamic World than on LUCAS. For example, \LeadModel{} reaches \LeadWorldAcc{} accuracy on expert-labeled land cover compared with \LeadLucasAcc{} on field-surveyed crops, reflecting the potentially greater difficulty of distinguishing specific crop types from a single season of $10~\mathrm{m}$ imagery relative to broader land-cover classes. At the same time, agents' self-reported confidence aligns well with empirical accuracy across every model tested (Supplementary Figure~\ref{fig:calibration}). Pooled across all models, annotations marked high confidence reach \AllHighAcc{} accuracy, compared with \AllMediumAcc{} at medium confidence and \AllLowAcc{} at low confidence, indicating that stated confidence could provide a useful signal for weighting training labels, filtering uncertain predictions, or flagging difficult sites for review.

\subsubsection{Polygon Labeling}
On the polygon-labeling benchmarks across \SfScoredChips{} scored Sen1Floods11 flood chips (\SfChips{} dispatched) and \LinzTiles{} LINZ Lower Hutt aerial tiles, aggregate scores for each of the 7 VLMs vary little across the \SfSeeds{} independent seeds, with between-seed standard deviation reaching at most \SfMaxIoUSd{} on Sen1Floods11 Pooled IoU and \LinzMaxFOneSeedSd{} on LINZ \mbox{F1@0.5} (Supplementary Sections~\ref{sec:supp-linz} and~\ref{sec:supp-sen1floods11}).

\begin{figure}[t]
\centering
\includegraphics[width=\textwidth]{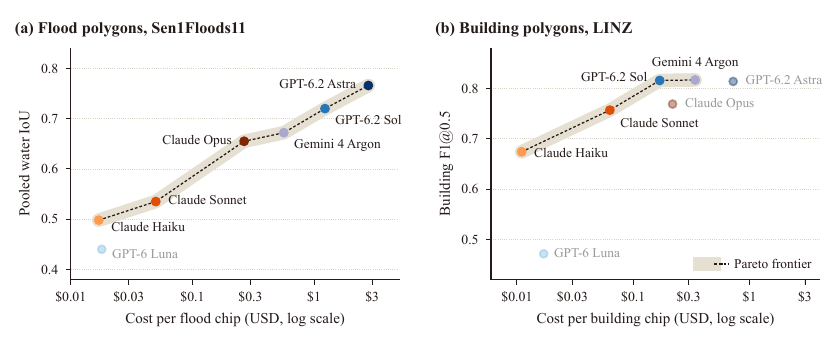}
\caption{Polygon-labeling accuracy against API cost per chip or tile (3-seed means at \texttt{high} reasoning effort).
(a)~Pooled water IoU on Sen1Floods11 rises steadily along the Pareto frontier up to \LeadModel{} (\$2.79 per chip).
(b)~Building detection (\mbox{F1@0.5}) on LINZ flattens above \$0.17 per tile, with GPT-6.2 Sol, Gemini~4 Argon, and \LeadModel{} within 0.003 of each other.
Off-frontier models are faded.}
\label{fig:polygon-pareto}
\end{figure}

\begin{figure}[tp]
\centering
{\small (a) Buildings on LINZ}\\[2pt]
\includegraphics[trim=0 19 76 0, clip]{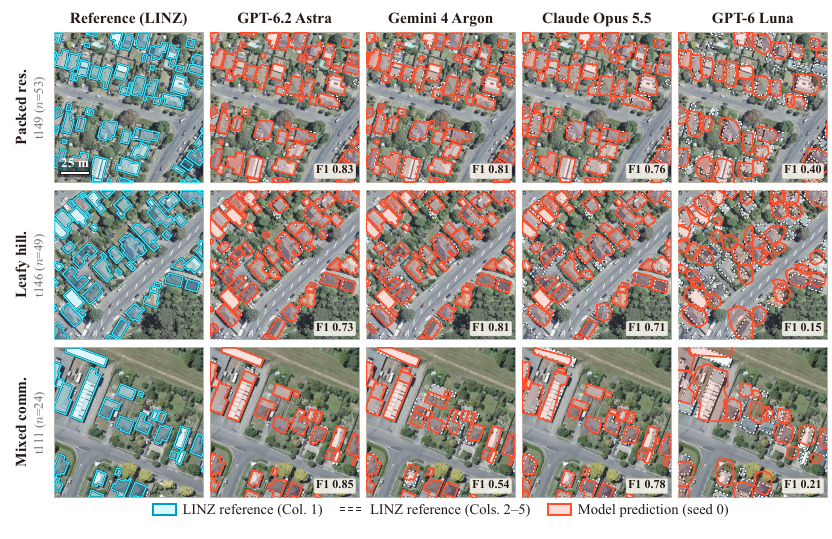}\\[6pt]
{\small (b) Floodwater on Sen1Floods11}\\[2pt]
\includegraphics[trim=0 18.5 63.5 0, clip]{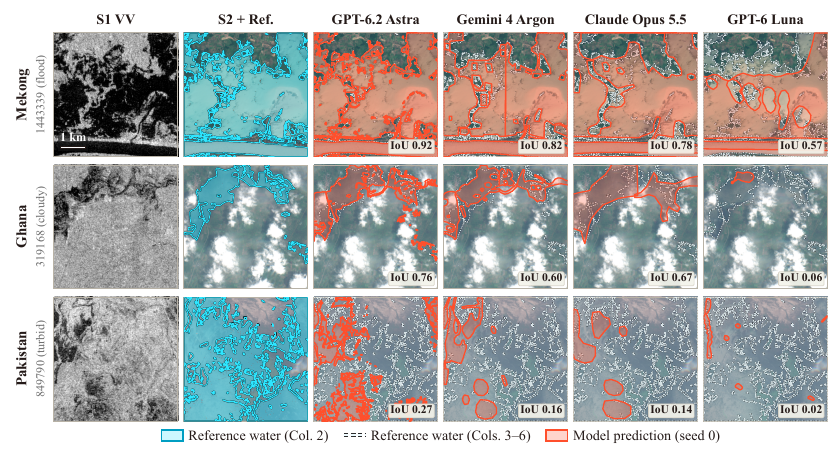}
\caption{Example outlines from GPT-6.2 Astra, Gemini~4 Argon, and Claude Opus~5.5 (seed 0) in coral over the reference contours (dashed white lines), with each example's water IoU or F1@0.5 in the lower right.
(a)~Three dense $128~\mathrm{m} \times 128~\mathrm{m}$ ($0.3~\mathrm{m}$) Lower Hutt tiles: packed residential (\texttt{t149}, $n=53$), leafy hillside (\texttt{t146}, $n=49$), and mixed commercial--residential (\texttt{t111}, $n=24$); the first column shows the LINZ reference footprints in cyan.
(b)~Three Sen1Floods11 test chips ($512 \times 512$ pixels at $10~\mathrm{m}$): a Mekong floodplain (\texttt{Mekong\_1443339}), a cloud-covered Ghana flood (\texttt{Ghana\_319168}) where Sentinel-1 VV backscatter shows water beneath the clouds, and a turbid flood in Pakistan (\texttt{Pakistan\_849790}); the first two columns show Sentinel-1 VV and Sentinel-2 RGB with the reference water in cyan.}
\label{fig:outlines}
\end{figure}

On Sen1Floods11 floodwater delineation, Pooled IoU rises consistently with model cost, reaching \SfAstraIoU{} for GPT-6.2 Astra at \$2.79 per flood chip, and every evaluated model except GPT-6 Luna lies on the cost--accuracy frontier (Figure~\ref{fig:polygon-pareto}a and Table~\ref{tab:labels}). However, these overall scores vary substantially across flood events, with GPT-6.2 Astra exceeding 0.85 pooled IoU in the Sri Lanka, Nigeria, Mekong, and India events, whereas in Pakistan it reaches \SfAstraPakistan{} and all other models remain below 0.30 (Supplementary Table~\ref{tab:sen1floods11-water-supp}). Moreover, across all 7 models, pixel-level precision consistently exceeds recall (Table~\ref{tab:labels}), which shows that agents more often miss water than over-predict it. At the chip level, Mean chip IoU also drops 19 to 25~points below Pooled IoU because roughly two-thirds of the test chips contain less than 5\% water. For instance, GPT-6.2 Astra reaches \SfAstraWaterHigh{} IoU on chips with $\ge 20\%$ water versus \SfAstraWaterLow{} on chips with $< 5\%$ water. Figure~\ref{fig:outlines}b shows qualitative examples of predicted flood outlines from GPT-6.2 Astra, Gemini~4 Argon, and Claude Opus~5.5 on three test chips.

In contrast to Sen1Floods11, GPT-6.2 Sol, Gemini~4 Argon, and GPT-6.2 Astra reach nearly identical building-detection scores on LINZ Lower Hutt, all within 0.003 of Gemini~4 Argon's \LinzArgonFOne{} \mbox{F1@0.5} even though their costs range from \$0.17 to \$0.72 per tile (Figure~\ref{fig:polygon-pareto}b and Table~\ref{tab:labels}). However, stricter overlap and contour metrics such as $\mathrm{AP}_{75}$, COCO $\mathrm{AP}$, \LinzBoundaryM~m Boundary IoU, and PoLiS distance separate these three models clearly from the Claude family (Table~\ref{tab:labels} and Supplementary Table~\ref{tab:linz-buildings-supp}). For instance, Claude Opus~5.5 nearly matches GPT-6.2 Astra on $\mathrm{AP}_{50}$ yet has almost twice the mean boundary error (\LinzOpusPolis~m versus \LinzAstraPolis~m PoLiS), reflecting looser roof contours and occasional small false positives on dense tiles (Figure~\ref{fig:outlines}a).

Unlike on Sen1Floods11, recall substantially exceeds precision for the four highest-scoring models on LINZ buildings, showing that agents more often produce false positives than miss existing roofs (Table~\ref{tab:labels}). Every model has lower AP on small roofs ($<50~\mathrm{m}^2$) than on medium or large roofs, but the size of the gap varies by model (Supplementary Table~\ref{tab:linz-buildings-supp}). By contrast, urban density has little effect on the leading models within the study area: pooled \mbox{F1@0.5} for GPT-6.2 Astra, GPT-6.2 Sol, and Gemini~4 Argon remains stable across sparse, medium-density, and dense tiles, whereas GPT-6 Luna degrades (Supplementary Table~\ref{tab:linz-buildings-supp}).

\subsection{Mapping}
\label{sec:map-results}

Because \LeadModel{} combines strong point accuracy with the highest pooled water IoU on Sen1Floods11 and the highest Boundary IoU on LINZ, we use it at \texttt{\LeadEffort} effort as the Labeler for all mapping experiments below.

\subsubsection{Staged Ablations}

\begin{figure}[!t]
\centering
\includegraphics[width=\textwidth]{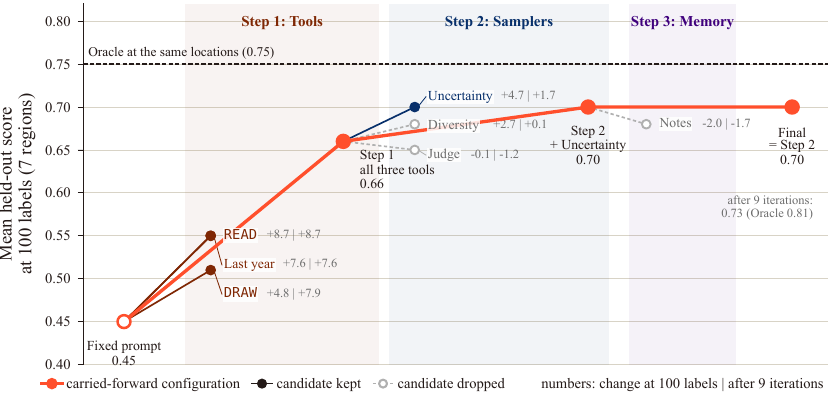}
\caption{Staged ablation across all \MapRegions{} mapping regions (mean held-out score over seeds at the 100-label budget; ``Last year'' averages over the 6 crop regions).
Each branch tests one candidate component alone on top of the previous stage's configuration and reports its paired change at 100 labels and after 9 iterations.
Components gaining at least 1~point after 9 iterations are kept and combined, leaving Step~2 as the final configuration.}
\label{fig:ablation-ladder}
\end{figure}

To test how each part of the DIRA loop affects map quality, we add tools, samplers, and memory across three sequential stages starting from the \textbf{Fixed prompt} baseline (Figure~\ref{fig:ablation-ladder}, Supplementary Table~\ref{tab:steps}, and Supplementary Figure~\ref{fig:curves}). In Step~1, each of the three Labeler tools improves held-out map quality on its own, and combining them raises the 100-label mean from \MeanFixed{} to \MeanTools{} across all \MapRegions{} regions. Looking across individual regions, \texttt{READ} brings the largest improvements in California and Marchfeld, which indicates that multi-date spectral and phenological profiles are particularly helpful for separating diverse crops. By comparison, \texttt{DRAW} helps most in Marchfeld and Lower Hutt, possibly because outlining small parcels and building footprints provides denser supervision per view. Access to ``Last year'' labels instead brings the largest gains in California and the Tagus valley, which we hypothesize is due to perennial orchards and vineyards remaining in place across seasons. Consistent with this, simply copying last year's reference map directly scores \TagusValleyPriorMap{} in the Tagus valley and \CaliforniaPriorMap{} in California, but drops to \IowaPriorMap{} in Iowa and \MarchfeldPriorMap{} in Marchfeld where fields rotate between seasons, indicating that Labelers still have to verify prior-year labels against current-season imagery. Finally, Iowa is the only region that already scores high under \textbf{Fixed prompt} (\IowaFixed{}), likely because it has only two major crops, whereas in California the Step~1 tools also help capture rare classes such as grapes and substantially reduce variance across seeds.

In Step~2, only the Uncertainty Sampler consistently improves map quality (Figure~\ref{fig:ablation-ladder}). When added to Step~1, it leads to higher scores in \UncertaintyRegionsUp{} of the \MapRegions{} regions, raising the mean by \MeanToolsUncertaintyDeltaText{} at 100 labels and by \MeanToolsUncertaintyEndDeltaText{} after all 9 iterations. By contrast, while the Diversity Sampler also helps early on, its effect drops to \MeanToolsDiversityEndDeltaText{} after 9 iterations, and the Judge shows no overall gain. We therefore keep only the Uncertainty Sampler in Step~2. Finally, in Step~3, even though Labelers actively use shared memory and save around \MemoryNotesPerRun{} notes per run, adding Notes does not improve overall results, so Step~2 remains our final configuration.

Across all \AllRuns{} regional mapping ablation runs, API costs at list prices total \$\AllUsd{} when counting Labeler calls, Judge calls, and retries, which comes to \$\AllUsdPerLabel{} per saved point or polygon annotation. Individually, a run with the final configuration averages \$\FinalUsdPerRun{} per map, ranging from \$\FinalUsdPerRunLow{} to \$\FinalUsdPerRunHigh{} across regions, and takes \FinalMinutesLow{} to \FinalMinutesHigh{} minutes with 12 parallel Labelers. By comparison, a \textbf{Fixed prompt} run averages \$\FixedUsdPerRun{} and \FixedMinutes{} minutes. The final configuration costs roughly three times as much per run and reaches a mean held-out score of \MeanFinal{} after 9 iterations.

\subsubsection{Gap to the Oracle}
\begin{figure}[p]
\centering
\includegraphics[width=\textwidth,height=0.83\textheight,keepaspectratio]{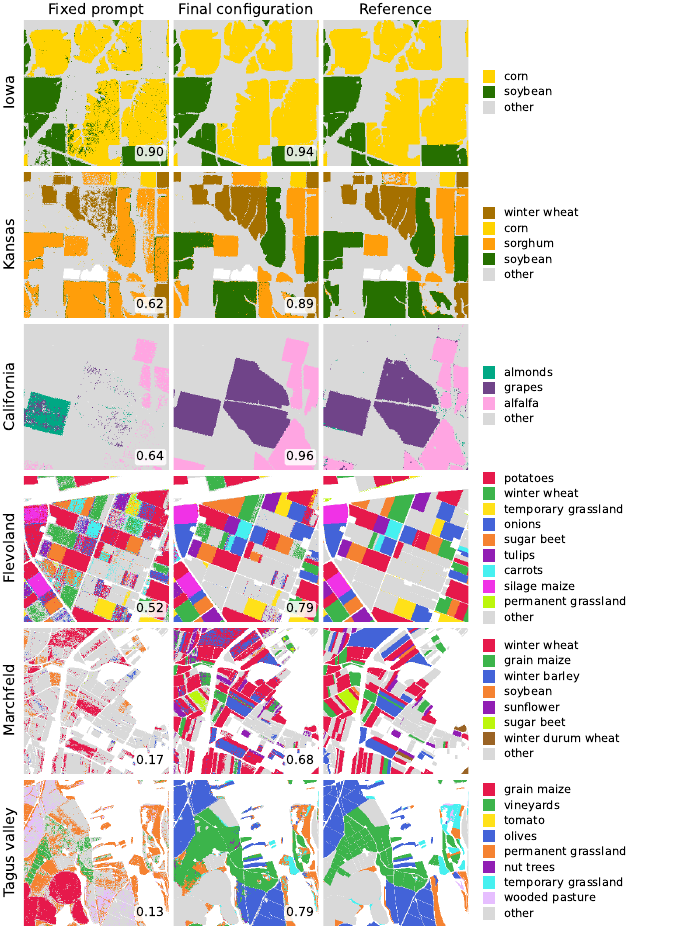}
\caption{Maps of the \OracleTestRegions{} crop regions learned from agent labels for seed 0, beside the reference.
Each row shows a 2.5~km window, a quarter of the region's side, where the final configuration after all 9 iterations improves most over ``Fixed prompt'', among windows with reference labels on at least half of their area.
The number in each map is its agreement with the reference: the share of labeled pixels whose class matches.
Supplementary Table~\ref{tab:steps} gives the scores of whole regions.
Scored crops are in color, every other class is gray, and land without a reference label is white.}
\label{fig:crops}
\end{figure}

To assess how much performance is lost to agent label noise, we compare each final DIRA map against the matched-location \textbf{Oracle}, which fits the same XGBoost Trainer on reference labels at the exact locations sampled during the run. Across all \MapRegions{} mapping regions, DIRA reaches a mean held-out score of \MeanFinal{} compared with \MeanOracle{} for the Oracle (Supplementary Table~\ref{tab:steps} and Figure~\ref{fig:crops}). This gap varies considerably across regions, however. In Iowa and California, which have only two and three scored crops, respectively, DIRA nearly matches the Oracle, whereas the largest differences occur in Marchfeld and the Tagus valley, where 7 to 8 scored crops are grown across smaller parcels and agent label accuracy drops to \MarchfeldLabelAccuracy{} and \TagusValleyLabelAccuracy{}.

Per-class error breakdowns indicate that most of these errors occur on classes that are hard to distinguish from a single season of $10~\mathrm{m}$ imagery (Supplementary Table~\ref{tab:per_class}). In the European regions, Labelers identify winter wheat reliably but frequently confuse winter barley and winter durum wheat, while also struggling to separate temporary from permanent grassland (which differ primarily in stand age) and scoring poorly on minor field vegetables such as carrots and tomatoes. We observe the same cereal confusion in the standalone point-labeling benchmarks: on LUCAS in Spain, \LeadModel{} classifies sunflower with high accuracy (\LeadSpainSunflowerAcc{}) while reaching only \LeadSpainBarleyAcc{} on barley and \LeadSpainCommonWheatAcc{} on common wheat. Among the US regions, Kansas proves the most challenging (\KansasLabelAccuracy{} label accuracy), with sorghum and soybean scoring substantially lower than corn. Notably, adding further agent annotations in Kansas beyond iteration~\KansasCurveBestIteration{} reduces the held-out map score from \KansasCurveBest{} to \KansasFinal{}, whereas the Oracle continues to improve as more locations are labeled.

More broadly, the difference relative to the Oracle increases as additional annotations accumulate across iterations (Supplementary Figure~\ref{fig:curves}). Averaged over the \OracleTestRegions{} crop regions, the DIRA maps score \OracleTestGapFirst{}~points below the matched-location Oracle after iteration~1 (around \OracleTestLabelsFirst{} labels) and \OracleTestGapLast{}~points below after iteration~9 (around \OracleTestLabelsLast{} labels), indicating diminishing returns from adding more noisy agent annotations compared with clean reference labels.

Although direct comparisons are approximate because study areas, class taxonomies, and evaluation metrics differ, published supervised crop-mapping benchmarks can provide useful context for these results. In the Netherlands, for instance, a recurrent network trained on multi-year farmer declarations across roughly 600,000 parcels reaches 0.74 macro-F1 over 10 classes from satellite imagery alone~\citep{barriere2024boosting}, while DIRA reaches \FlevolandFinal{} macro-F1 over 9 crops in Flevoland from a few hundred agent labels. Elsewhere in Europe, a recurrent network trained on roughly one million labeled samples in Austria reaches 0.85 overall accuracy across 16 classes~\citep{weikmann2021timesen2crop}, and on EuroCropsML in Estonia (with up to 500 labeled parcels per class across 127 classes) a Transformer reaches 0.57 overall accuracy when trained from scratch and 0.66 after pretraining on neighboring Latvia~\citep{reuss2025eurocropsml}.

\subsubsection{Mapping a Whole City}
To test how DIRA scales to larger areas, we next map building footprints across the full $\LinzMapImagedKmSq~\mathrm{km}^2$ urban area of Lower Hutt. Whereas the staged ablations used a lightweight XGBoost Trainer on $5 \times 5$ pixel RGB windows over a smaller $1.5~\mathrm{km}$ building block for consistency across all \MapRegions{} regions, this citywide campaign trains a MobileNetV3-Large U-Net directly on the aerial imagery. Under our plateau stopping criterion, all three seeds stop after round~\LinzMapPlatTwoZeroFourRounds{} or~\LinzMapPlatTwoZeroThreeRounds{}, once agents have completed \LinzMapPlatTwoZeroFourTrn{} to \LinzMapPlatTwoZeroThreeTrn{} training tiles (\LinzMapPlatTwoZeroFourAsgn{} to \LinzMapPlatTwoZeroThreeAsgn{} assigned) covering \LinzMapPlatAreaPct{} of the imaged area. Evaluated on the held-out cells, the resulting citywide maps reach a mean IoU of \LinzMapPlatMeanIoU{} $\pm$ \LinzMapPlatSdIoU{} (\LinzMapPlatMeanFOne{} $\pm$ \LinzMapPlatSdFOne{} F1), which is within five points of the agents' own \texttt{DRAW} outlines on their training tiles (\LinzMapPlatAgentTileIoU{} IoU and \LinzMapPlatAgentTileFOne{} F1).

Across all runs, agent labeling accounts for nearly all of the wall-clock time and API expense in the loop.
With \LinzMapBatchTiles{} parallel GPT-6.2 Astra agents and a single V100 GPU, each campaign completes in just over two hours of active runtime, of which U-Net training takes under two minutes in total and citywide sliding-window inference takes roughly two minutes per round.
At API list prices, a campaign of this spatial extent costs \LinzMapPlatMeanCost{} $\pm$ \LinzMapPlatSdCost{} on average, whereas asking the agents to outline all \LinzMapValidTiles{} valid tiles across Lower Hutt directly at the same per-tile cost would cost roughly \LinzMapExhCost{}.
For context, networks trained on about 130,000 building outlines in the WHU Christchurch dataset at 0.3~m resolution reach 0.88 to 0.92 IoU~\citep{ji2019fully,li2024uanet}.

\subsection{National Scale: 2026 Long-Rains Maize in Kenya}
\label{sec:kenya}
\begin{figure}[htbp]
\centering
\includegraphics[width=\textwidth]{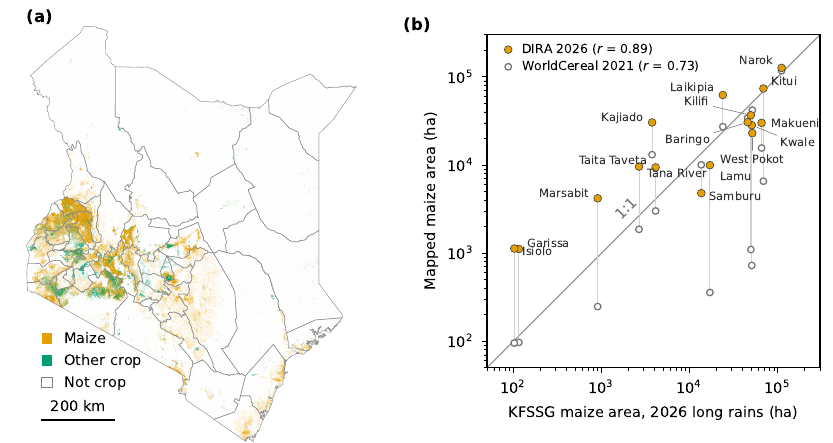}
\caption{A national maize map of Kenya for the 2026 long rains from agent labels.
(a)~Maize and other crops; each 500~m cell's color deepens with its crop share.
(b)~Maize area by county from the map (filled) and from the 2021 WorldCereal maize map (open) against the area planted in the 2026 long rains reported by the Kenya Food Security Steering Group, for the 16 counties it assesses in full, on log scales; gray lines join each county's two values, $r$ is the log-scale correlation, and the diagonal marks equal areas.}
\label{fig:kenya}
\end{figure}

To test DIRA at operational scale, we mapped 2026 long-rains maize across Kenya at 20~m resolution (Figure~\ref{fig:kenya}a).
In Kenya, field data are scarce, and smallholder farms mix maize with other crops, trees, and uncultivated land within the same satellite pixel~\citep{nakalembe2023aieo,jin2019kenya}, so identifying maize requires reading both field context and seasonal vegetation change.

For the Dataset, we built 9 monthly Sentinel-2 Level-2A mosaics from January through September 2026, each with 12 bands on a 10~m grid, shared by both Labelers and the Encoder (Supplementary Section~\ref{sec:supp-kenya}).
For the Encoder, we used \texttt{OlmoEarth-v1\_2-Tiny} to extract a fixed 192-dimensional feature vector for each 20~m unit from the monthly mosaics~\citep{herzog2025olmoearth}.
We wrote a brief describing planting, growth, and harvest timing across Kenya's western, Rift Valley, central highland, eastern dryland, and coastal farming zones, without including any information from the 2026 season such as field surveys or county statistics.

Under this setup, we ran 48 parallel \KenyaRunModel{} Labelers at \texttt{high} reasoning effort for 60 iterations through the GitHub Copilot CLI, pairing a Random Forest Trainer with Uncertainty, Mistake, and \KenyaRunModel{} Judge Samplers, Notes, prior-season practice examples, and web access based on separate experimentation (Supplementary Section~\ref{sec:supp-kenya}). To keep iterations fast at national scale, DIRA predicted at most 300 tiles per round instead of remapping the whole country after every batch, and then applied the final Random Forest to every tile in Kenya after iteration 60. Overall, the campaign ran for 34~hours and collected \KenyaKeptLabels{} kept labels while Labelers abstained \KenyaAbstained{} times (roughly 20\% of their answers), at a total API cost of \$\KenyaCost{}, or \$\KenyaCostPerLabel{} per kept label. From this final map, we estimate \KenyaMaizeArea{} million hectares of maize and \KenyaCropArea{} million hectares of cropland nationally. No national statistic is yet available for the 2026 long rains. For comparison, Kenya grew 2.41 million hectares of maize over the whole of 2024~\citep{knbs2025agriculture}.

Because Kenya lacks a national ground-truth map, we instead evaluate our map at the county level against planted-area reports from the Kenya Food Security Steering Group~\citep{kfssg2026lra}, keeping the 16 assessments that cover whole counties and excluding partial-county reports. Across these counties, DIRA's mapped maize areas reach a log-scale Pearson correlation of \KenyaPearson{} (95\% bootstrap interval \KenyaPearsonInterval{}) and a Spearman correlation of \KenyaSpearman{} with the reported totals (Figure~\ref{fig:kenya}b). Importantly, this agreement is not driven by county size, as total county land area correlates at \KenyaAreaPearson{} on a log scale with reported maize area.

For comparison, we also summed the 2021 WorldCereal long-rains maize map~\citep{vantricht2023worldcereal} over the same 16 counties, as the most recent open, peer-reviewed maize map available for Kenya. Across the 16 counties, the WorldCereal maize map has a log-scale Pearson correlation of \KenyaWorldCerealPearson{} (95\% interval \KenyaWorldCerealInterval{}) with reported maize area. DIRA's correlation is \KenyaWorldCerealGain{} higher than that of the WorldCereal maize map, but the interval for the difference includes zero (\KenyaWorldCerealGainInterval{}). The corresponding correlation for the WorldCereal cropland map is \KenyaWorldCerealCropPearson{}. In individual counties, WorldCereal maps very little maize in Kilifi, Kwale, Lamu, and Kitui, which raises its mean absolute error across the 16 counties to \KenyaWorldCerealMeanAbsError{}~hectares versus \KenyaMeanAbsError{}~hectares for DIRA (median absolute error \KenyaWorldCerealMedianAbsError{} versus \KenyaMedianAbsError{}~hectares).
In relative terms, however, WorldCereal comes closer to reported areas in most other counties, with a median relative absolute error of \KenyaWorldCerealMedianRelError{}\% versus \KenyaMedianRelError{}\% for DIRA and estimates within a factor of two in \KenyaWorldCerealWithinTwo{} counties versus \KenyaWithinTwo{}.
Summed across all 16 counties, DIRA maps \KenyaCountyMaize{}~hectares of maize, or \KenyaToKfssgRatio{} times the reported \KfssgCountyMaize{}~hectares.
This close aggregate total and strong county ranking do not imply consistent relative accuracy in every county, because small false-positive rates over large arid and semi-arid counties such as Garissa, Isiolo, Kajiado, and Laikipia produce large relative overestimates, whereas mixed smallholder counties such as Makueni and West Pokot are underestimated. In addition, these totals remain direct pixel counts from a draft map and are not statistically adjusted area estimates from a probability sample~\citep{olofsson2014good}.

\section{Conclusion and Future Work}
In this report, we introduced DIRA, an open-source agentic harness for standalone Earth observation data annotation and iterative scalable mapping without human annotators. By pairing parallel VLM agents with lightweight prediction models, pretrained EO representations, and active sampling, DIRA makes it practical to use the capabilities of frontier VLMs for actionable insights. Across diverse evaluation settings spanning radar-optical flood delineation, urban building footprints, global land cover, and regional-to-national seasonal crop mapping, three consistent trends emerge. First, frontier VLMs can produce reliable annotations when given interactive access to multi-scale, multi-temporal, and multi-spectral imagery through \texttt{READ} and \texttt{DRAW}. Second, agents' self-reported confidence in our experiments aligns well with empirical label accuracy. And third, equipping agents with richer evidence and active feedback substantially improves downstream maps: at a matched 100-label budget, interactive tools and prior-year labels raise mean map scores by \MeanToolsDeltaText{} and uncertainty sampling adds a further \MeanToolsUncertaintyDeltaText{}.

Despite these promising results, several limitations remain. In four of our \MapRegions{} mapping regions, the final DIRA maps score 9 to 21~points below models trained on reference labels at the same locations, with errors concentrated on fine-grained classes that are difficult to separate from a single season of imagery, such as closely related winter cereals or temporary versus permanent grassland. More broadly, label quality depends on both the visual capabilities of the underlying VLM and the task brief, since missing or imprecise cues directly influence the resulting annotations. Finally, while our benchmarks compare DIRA against existing reference datasets, we have not yet evaluated it side by side with human experts in controlled annotation campaigns.

Even with these limitations, seeing a single modular framework work across flood delineation, citywide building mapping, and national smallholder crop monitoring is an encouraging step for Earth observation in regions where curated labels have long been too slow or costly to collect. As frontier VLMs continue to improve, agentic workflows like DIRA can directly benefit from stronger visual reasoning, enabling rapid post-disaster mapping within hours of image acquisition, regular seasonal crop and land-change monitoring in underrepresented areas, and hybrid campaigns that direct scarce human expertise to the most ambiguous locations. By releasing DIRA as an open-source harness, we hope to encourage further work across the Earth observation and AI communities on geographically diverse VLM benchmarks, better ways to encode and refine remote sensing expertise in task briefs, and spatial active-learning and visual critique loops designed for noisy, cost-varying agent annotators.

\FloatBarrier
\printbibliography

\clearpage
\appendix
\renewcommand{\thesection}{S\arabic{section}}
\setcounter{table}{0}
\renewcommand{\thetable}{S\arabic{table}}
\renewcommand{\theHtable}{supp.\arabic{table}}
\setcounter{figure}{0}
\renewcommand{\thefigure}{S\arabic{figure}}
\renewcommand{\theHfigure}{supp.\arabic{figure}}
\section*{Supplementary materials}
\let\FloatBarrier\relax

\section{Labeling Interfaces: The \texttt{READ} and \texttt{DRAW} tools}
\label{sec:supp-read-write}
The \textbf{Labeler} agent interacts with imagery through the \texttt{READ} and \texttt{DRAW} tools as defined in Tables~\ref{tab:read} and~\ref{tab:draw}.

\begin{table}[htb!]
\centering
\small
\caption{Arguments of \texttt{READ}. The regional arguments are mutually exclusive.}
\label{tab:read}
\begin{tabular}{@{}lp{0.72\linewidth}@{}}
\toprule
Argument & Meaning \\
\midrule
\multicolumn{2}{@{}l}{\emph{Pixel Value Table Output}} \\
\texttt{lon, lat} & Returns a table with values from every band, averaged over the unit at that coordinate, along with the number of valid pixels. \\
\texttt{x, y} & Returns a table at that pixel of the current view. \\
\multicolumn{2}{@{}l}{\emph{Rendered Image Output}} \\
\texttt{lon, lat, buffer} & Returns an image of the square extending \texttt{buffer} meters from the coordinate. \\
\texttt{view} & Returns an image of a box. The box is specified as west, south, east, north in degrees. \\
\texttt{zoom} & Returns an image of a box given as left, top, right, bottom in pixels of the current view. Used to zoom in, zoom out, or pan. \\
(none) & Returns the current view again, e.g., with other bands or dates. \\
\midrule
\multicolumn{2}{@{}l}{\emph{Data Definitions}} \\
\texttt{dataset} & Dataset to read by name. \texttt{"labels"} lists the stored labels and notes in the current view. \\
\texttt{bands} & One band for a grayscale image, or three for RGB. \\
\texttt{expression} & A formula over band names, e.g., \texttt{(B08-B04)/(B08+B04)}, in place of bands. \\
\texttt{period} & Dates or date ranges to include. Default is all dates. \\
\texttt{stat} & Collapses a table over dates: mean, median, min, max, range, std, peak. \\
\texttt{overlay} & \texttt{["labels"]} draws stored labels and notes on the image. \\
\bottomrule
\end{tabular}
\end{table}

\begin{table}[htb!]
\centering
\small
\caption{\texttt{DRAW} creates both point and polygon annotations and saves notes to \textbf{Memory}.}
\label{tab:draw}
\begin{tabular}{@{}lp{0.78\linewidth}@{}}
\toprule
Argument & Meaning \\
\midrule
\texttt{shape} & \texttt{[x, y]} for a point or \texttt{[[x, y], ...]} for a polygon. Defined in pixels of the current view and converted to coordinates by DIRA. \\
\texttt{label} & One of the target classes. \\
\texttt{note} & Free text constituting memory for later Labelers. \\
\texttt{attributes} & Additional attributes, such as confidence and reason. \\
\bottomrule
\end{tabular}
\end{table}

\section{Point-labeling study}
\label{sec:supp-labels}

In the point-labeling study, we compare \StudyModels{} base models as Labelers, with no Samplers, memory, or Trainer (polygon-labeling benchmarks are detailed in Supplementary Sections~\ref{sec:supp-linz} and~\ref{sec:supp-sen1floods11}).
Labelers use \texttt{READ} to pan, zoom, and inspect all bands, indices, and dates, with web access disabled.
Every location gets one valid class, a confidence level, and a short reason.
Claude and GPT models run at \texttt{low}, \texttt{medium}, and \texttt{high} reasoning effort.
On these point benchmarks, Gemini models run at \texttt{low} and \texttt{medium} effort only, because higher effort multiplies both cost and runtime severalfold.

LUCAS 2022 is a field survey in which surveyors visit each point and record the crop on the ground.
We use points from its Copernicus module, where the surveyor also marks how far the same cover extends, and keep points at least 10~m inside that area.
We select the smallest square in Germany (250~km), France (200~km), and Spain (350~km) containing at least 8 crops with 25 or more points, and pair each square with 14-day Sentinel-2 medoid composites from October 2021 to November 2022.
Because a post-harvest visit can record the next season's crop, we keep cereals, rapeseed, and dry pulses only for visits on or before 31 August 2022, while keeping all visits for summer, forage, and permanent crops; each task includes the survey visit date.

The Dynamic World tiles are single 5~km Sentinel-2 scenes labeled independently by three experts.
We keep only pixels that are at least three pixels from any other class and on which all three experts agree.

We sample up to 25 locations per class: \LucasDeSites{} in Germany (\LucasDeClasses{} crops), \LucasFrSites{} in France (\LucasFrClasses{} crops), \LucasEsSites{} in Spain (\LucasEsClasses{} crops), and \WorldSites{} on Dynamic World (\WorldClasses{} classes).
Each model labels every location \StudyRepeatsText{} in separate sessions, and all planned jobs completed.
A job that saves no label counts as wrong: \StudyLabelsSaved{} percent of jobs saved a label, and at least \StudyLabelsSavedLowest{} percent did so for every model and effort.

Label accuracy is the share of labels that name the location's reference class.
We average it over the classes of each benchmark, then over the three LUCAS regions, and then over LUCAS and Dynamic World.
On LUCAS, we score the crops that cover at least 3 percent of the region's cropped area in official statistics and have at least 20 surveyed locations; Labelers still choose from the full crop list.

\begin{table}[t]
\centering
\scriptsize
\setlength{\tabcolsep}{4pt}
\begin{tabular}{@{}llrrrrrrrr@{}}
\toprule
Model & Effort & Germany & France & Spain & LUCAS & Dynamic World & Mean & \$ per label & Seconds \\
\midrule
Claude Haiku 5.5 & low & 0.34$_{\pm.06}$ & 0.44$_{\pm.06}$ & 0.49$_{\pm.07}$ & 0.42$_{\pm.03}$ & 0.66$_{\pm.04}$ & 0.54$_{\pm.03}$ & 0.002 & 21 \\
 & medium & 0.34$_{\pm.06}$ & 0.50$_{\pm.06}$ & 0.47$_{\pm.06}$ & 0.44$_{\pm.04}$ & 0.67$_{\pm.04}$ & 0.55$_{\pm.03}$ & 0.002 & 23 \\
 & high & 0.34$_{\pm.07}$ & 0.60$_{\pm.06}$ & 0.51$_{\pm.07}$ & 0.49$_{\pm.04}$ & 0.72$_{\pm.04}$ & 0.60$_{\pm.03}$ & 0.003 & 29 \\
\addlinespace
Claude Sonnet 5.5 & low & 0.41$_{\pm.07}$ & 0.61$_{\pm.07}$ & 0.49$_{\pm.06}$ & 0.50$_{\pm.04}$ & 0.68$_{\pm.05}$ & 0.59$_{\pm.03}$ & 0.022 & 15 \\
 & medium & 0.46$_{\pm.07}$ & 0.63$_{\pm.06}$ & 0.52$_{\pm.07}$ & 0.54$_{\pm.04}$ & 0.70$_{\pm.05}$ & 0.62$_{\pm.03}$ & 0.022 & 15 \\
 & high & 0.56$_{\pm.08}$ & 0.71$_{\pm.06}$ & 0.58$_{\pm.07}$ & 0.61$_{\pm.04}$ & 0.78$_{\pm.04}$ & 0.70$_{\pm.03}$ & 0.026 & 17 \\
\addlinespace
Claude Opus 5.5 & low & 0.64$_{\pm.08}$ & 0.78$_{\pm.06}$ & 0.65$_{\pm.06}$ & 0.69$_{\pm.04}$ & 0.78$_{\pm.04}$ & 0.73$_{\pm.03}$ & 0.044 & 17 \\
 & medium & 0.72$_{\pm.08}$ & 0.76$_{\pm.07}$ & 0.64$_{\pm.07}$ & 0.71$_{\pm.04}$ & 0.81$_{\pm.04}$ & 0.76$_{\pm.03}$ & 0.050 & 19 \\
 & high & 0.72$_{\pm.07}$ & 0.80$_{\pm.06}$ & 0.65$_{\pm.06}$ & 0.72$_{\pm.04}$ & 0.81$_{\pm.04}$ & 0.77$_{\pm.03}$ & 0.057 & 21 \\
\midrule
GPT-6 Luna & low & 0.29$_{\pm.05}$ & 0.39$_{\pm.06}$ & 0.47$_{\pm.06}$ & 0.38$_{\pm.03}$ & 0.59$_{\pm.05}$ & 0.48$_{\pm.03}$ & 0.001 & 20 \\
 & medium & 0.37$_{\pm.07}$ & 0.47$_{\pm.06}$ & 0.54$_{\pm.06}$ & 0.46$_{\pm.04}$ & 0.67$_{\pm.05}$ & 0.56$_{\pm.03}$ & 0.002 & 27 \\
 & high & 0.40$_{\pm.07}$ & 0.52$_{\pm.06}$ & 0.54$_{\pm.07}$ & 0.49$_{\pm.04}$ & 0.70$_{\pm.04}$ & 0.60$_{\pm.03}$ & 0.002 & 31 \\
\addlinespace
GPT-6.2 Sol & low & 0.59$_{\pm.07}$ & 0.73$_{\pm.07}$ & 0.56$_{\pm.07}$ & 0.63$_{\pm.04}$ & 0.82$_{\pm.04}$ & 0.72$_{\pm.03}$ & 0.016 & 16 \\
 & medium & 0.63$_{\pm.07}$ & 0.74$_{\pm.06}$ & 0.60$_{\pm.07}$ & 0.66$_{\pm.04}$ & 0.87$_{\pm.04}$ & 0.77$_{\pm.03}$ & 0.028 & 23 \\
 & high & 0.68$_{\pm.08}$ & 0.76$_{\pm.07}$ & 0.61$_{\pm.06}$ & 0.68$_{\pm.04}$ & 0.87$_{\pm.04}$ & 0.77$_{\pm.03}$ & 0.036 & 28 \\
\addlinespace
GPT-6.2 Astra & low & 0.69$_{\pm.08}$ & 0.84$_{\pm.06}$ & 0.62$_{\pm.07}$ & 0.72$_{\pm.04}$ & 0.83$_{\pm.04}$ & 0.77$_{\pm.03}$ & 0.096 & 26 \\
 & medium & 0.72$_{\pm.08}$ & 0.84$_{\pm.06}$ & 0.63$_{\pm.07}$ & 0.73$_{\pm.04}$ & 0.86$_{\pm.04}$ & 0.80$_{\pm.03}$ & 0.102 & 27 \\
 & high & 0.75$_{\pm.08}$ & 0.85$_{\pm.06}$ & 0.65$_{\pm.07}$ & 0.75$_{\pm.04}$ & 0.87$_{\pm.04}$ & 0.81$_{\pm.03}$ & 0.116 & 30 \\
\midrule
Gemini 4 Argon & low & 0.70$_{\pm.07}$ & 0.85$_{\pm.05}$ & 0.65$_{\pm.07}$ & 0.73$_{\pm.04}$ & 0.88$_{\pm.04}$ & 0.81$_{\pm.03}$ & 0.043 & 46 \\
 & medium & \textbf{0.81}$_{\pm.07}$ & 0.86$_{\pm.05}$ & 0.68$_{\pm.07}$ & 0.79$_{\pm.03}$ & \textbf{0.90}$_{\pm.04}$ & 0.84$_{\pm.02}$ & 0.057 & 57 \\
\addlinespace
Gemini 4 Carbon & low & \textbf{0.81}$_{\pm.06}$ & 0.86$_{\pm.05}$ & 0.69$_{\pm.07}$ & 0.78$_{\pm.04}$ & 0.89$_{\pm.04}$ & 0.84$_{\pm.02}$ & 0.117 & 77 \\
 & medium & \textbf{0.81}$_{\pm.07}$ & 0.86$_{\pm.05}$ & \textbf{0.74}$_{\pm.06}$ & \textbf{0.80}$_{\pm.03}$ & \textbf{0.90}$_{\pm.03}$ & \textbf{0.85}$_{\pm.02}$ & 0.217 & 166 \\
\addlinespace
Gemini 4 Neon & low & 0.76$_{\pm.08}$ & \textbf{0.88}$_{\pm.05}$ & 0.67$_{\pm.07}$ & 0.77$_{\pm.04}$ & 0.85$_{\pm.04}$ & 0.81$_{\pm.03}$ & 0.071 & 42 \\
 & medium & \textbf{0.81}$_{\pm.07}$ & \textbf{0.88}$_{\pm.05}$ & 0.72$_{\pm.06}$ & \textbf{0.80}$_{\pm.03}$ & 0.87$_{\pm.04}$ & 0.84$_{\pm.03}$ & 0.138 & 67 \\
\bottomrule
\end{tabular}
\caption{Label accuracy on surveyed and expert-labeled locations, for every model and reasoning effort: the mean over classes of the share of labels that name the location's class.
LUCAS is the mean of its three regions, and Mean is the mean of LUCAS and Dynamic World.
The subscript is the half-width of the 95 percent bootstrap interval over locations, and the highest accuracy in each accuracy column is in bold.
Cost uses API-listed prices and the logged tokens; Seconds gives the median time per label.}
\label{tab:labels_model}
\end{table}

\begin{figure}[htbp]
\centering
\includegraphics[width=\textwidth]{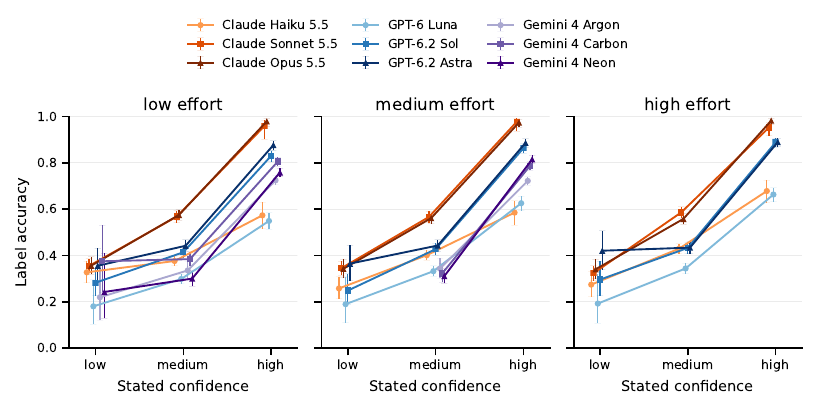}
\caption{Label accuracy on the point benchmarks by the Labeler's stated confidence, for every model at each reasoning effort.
Gemini models ran only at \texttt{low} and \texttt{medium} effort.
Error bars are 95 percent Wilson intervals, which treat the repeated labels of a location as independent, and a level with fewer than 30 of a model's labels is left out.}
\label{fig:calibration}
\end{figure}

\section{Experimental protocol}
\label{sec:supp-protocol}

\subsection{Regions and Data}
Supplementary Table~\ref{tab:cases} lists the imagery, period, region, and scored classes for the four labeling benchmarks and seven regional mapping ablations.

\begin{table}[t]
\centering
\scriptsize
\begin{tabular}{@{}>{\raggedright\arraybackslash}p{0.11\textwidth}>{\raggedright\arraybackslash}p{0.16\textwidth}>{\raggedright\arraybackslash}p{0.08\textwidth}>{\raggedright\arraybackslash}p{0.19\textwidth}>{\raggedright\arraybackslash}p{0.32\textwidth}@{}}
\toprule
Benchmark & Imagery & Period & Region & Classes \\
\midrule
 & & 2021--2022 & Germany, 190 locations & common wheat, maize, barley, rapeseed \\
 & & 2021--2022 & France, 199 locations & common wheat, barley, rapeseed, maize, sugar beet \\
\multirow{-3}{*}{LUCAS} & \multirow{-3}{*}{Sentinel-2 biweekly} & 2021--2022 & Spain, 273 locations & barley, common wheat, sunflower, vineyards, olive groves, dry pulses \\
\addlinespace
Dynamic World & Sentinel-2 scene & 2017--2019 & 161 scenes, 225 locations & water, trees, grass, flooded vegetation, crops, shrub and scrub, built, bare, snow and ice \\
\addlinespace
LINZ & 0.3 m aerial imagery & 2021 & Lower Hutt, 150 tiles of 128 m & building (polygons) \\
\addlinespace
Sen1Floods11 & Sentinel-1 and Sentinel-2 & 2016--2019 & 88 scored chips (89 dispatched) from 10 flood events & water (polygons) \\
\midrule
 & & 2024--2025 & Flevoland & potatoes, winter wheat, temporary grassland, onions, sugar beet, tulips, carrots, silage maize, permanent grassland \\
 & & 2024--2025 & Marchfeld & winter wheat, grain maize, winter barley, soybean, sunflower, sugar beet, winter durum wheat \\
\multirow{-3}{*}{EuroCrops} & \multirow{-3}{*}{Sentinel-2 biweekly} & 2024--2025 & Tagus valley & grain maize, vineyards, tomato, olives, permanent grassland, nut trees, temporary grassland, wooded pasture \\
\addlinespace
 & & 2025 & Iowa & corn, soybean \\
 & & 2024--2025 & Kansas & winter wheat, corn, sorghum, soybean \\
\multirow{-3}{*}{CDL} & \multirow{-3}{*}{Sentinel-2 biweekly} & 2025 & California & almonds, grapes, alfalfa \\
\addlinespace
LINZ & 0.3 m aerial imagery & 2021 & Lower Hutt & building \\
\bottomrule
\end{tabular}
\caption{The benchmarks.
Each crop mapping region also has an unscored \emph{other} class.
The mapping loop does not see the evaluation labels; we use them to score held-out tiles.
The top block lists the labeling benchmarks and the bottom block the regional mapping ablations; for LUCAS, the table lists the scored crops.}
\label{tab:cases}
\end{table}

The three European boxes are in the Flevoland polders of the Netherlands, in the Marchfeld east of Vienna in Austria, and in the Tagus valley in Portugal.
In each country, we search a region for the 10~km window with the most crops that each cover at least 2 percent of the declared area, and require declarations on at least half of the window.
Farmers declared 85 percent of the Dutch box, 69 percent of the Austrian box, and 58 percent of the Portuguese box; we do not score the rest.
Each box uses 28 Sentinel-2 composites from October 2024 to November 2025.

The three CDL regions are Dallas County west of Des Moines, Iowa; McPherson County, Kansas; and Kern County near Wasco and Shafter, California.
Iowa uses 16 composites from April to November 2025, Kansas uses 28 from October 2024 to November 2025, and California uses 24 from January to December 2025.
The Kansas series includes the preceding autumn to capture winter wheat.
Each Sentinel-2 composite contains 10 bands, B02--B08, B8A, B11, and B12, with reflectance expressed from zero to one.

\begin{figure}[!t]
\centering
\includegraphics[width=\textwidth]{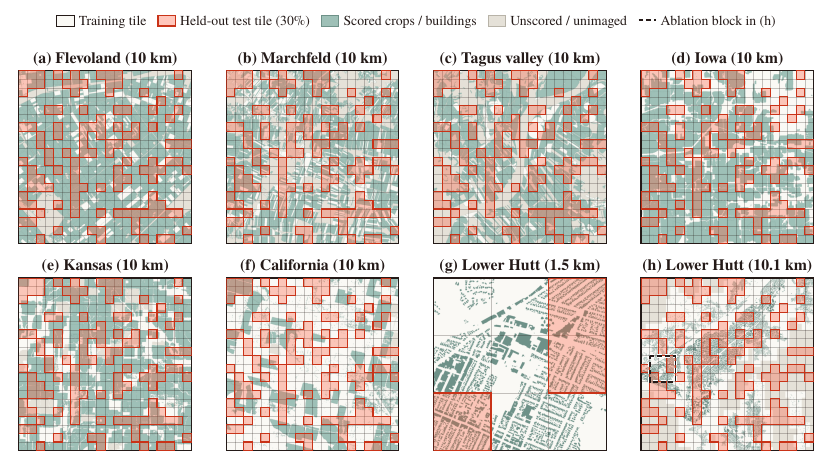}
\caption{Spatial training and held-out test splits (approximately 30 percent) across the mapping benchmarks.
(a--f)~The six $10~\mathrm{km} \times 10~\mathrm{km}$ crop regions, each divided into $20 \times 20$ tiles of $500~\mathrm{m}$ (120 held out, 30 percent), shown over declared farmer parcels in Europe and the Cropland Data Layer in the United States.
(g)~The $1.51~\mathrm{km} \times 1.51~\mathrm{km}$ Lower Hutt building ablation block of $3 \times 3$ tiles of $504~\mathrm{m}$ (3 held out, 33 percent) over LINZ building outlines.
(h)~The $10.08~\mathrm{km} \times 10.08~\mathrm{km}$ citywide Lower Hutt grid of $20 \times 20$ cells of $504~\mathrm{m}$ (\LinzMapHeldCells{} held out, 30 percent), with the dashed square marking the ablation block in~(g).}
\label{fig:splits}
\end{figure}

The building region is the 3 by 3 block of 504~m tiles in Lower Hutt that has full imagery, 3 held-out tiles, and the most building pixels.
Figure~\ref{fig:splits} maps the training and held-out tile splits across all six crop regions, the Lower Hutt ablation block, and the citywide Lower Hutt grid.

\subsection{Scored Crops}
Labelers choose from the full class list of each region, but we score only major crops covering at least 3 percent of regional cropped area in official statistics and at least 1 percent of held-out reference area (or at least 20 surveyed locations for LUCAS).
We fixed these lists from official regional statistics before computing any scores (Supplementary Table~\ref{tab:cases}); in the crop mapping regions, all other classes merge into an unscored \emph{other} class.

\subsection{Briefs}
A separate agent (Claude Opus 5.5 at \texttt{high} effort) writes each brief from a task card naming the task, place, period, imagery, and classes.
For crop benchmarks, it consults public web sources for crop calendars and visual cues, with reference-data domains blocked; for land cover, buildings, and water, it relies on its own knowledge without web access.
No brief uses reference labels or evaluation scores, and Labelers and Samplers run without web access.

\subsection{Loop Implementation}
In the ablations, Fixed prompt serves only true-color bands in one image per Labeler (showing 12 evenly spaced dates for crops).
Last year adds a Dataset with the prior year's reference labels (2024 CDL in the US; 2024 farmer declarations in Europe) without prior-season imagery.

Each Labeler receives the brief, its location, and any Sampler hint, starting on a 500~m view for crops or a 64~m view for buildings.
The XGBoost Trainer (200 trees, depth 6, learning rate 0.1, 30 percent feature subsampling, seed 42) fits all labeled units (keeping the newest label when a unit is labeled twice) and predicts every unit.
Labelers never see the predicted map, keeping their labels independent of Trainer errors.
With \texttt{DRAW}, the brief instructs each Labeler to label its assigned location first and then any other certain objects in view, prioritizing accuracy over volume.
The Uncertainty Sampler selects non-overlapping view-sized windows with the highest summed unlabeled uncertainty, starting each Labeler on the most certain unit near the window's center with a hint that the map is unsure about the view; until labels cover at least two classes, it samples at random.
The Diversity Sampler standardizes features from up to 8,192 unlabeled units, clusters them with k-means into as many clusters as total labels and tasks, and selects the unit nearest the center of each least-labeled cluster (largest clusters first).
Ablation runs stop at 9 iterations with no early stopping or spending cap.

\begin{figure}[p]
\centering
\includegraphics[height=0.78\textheight]{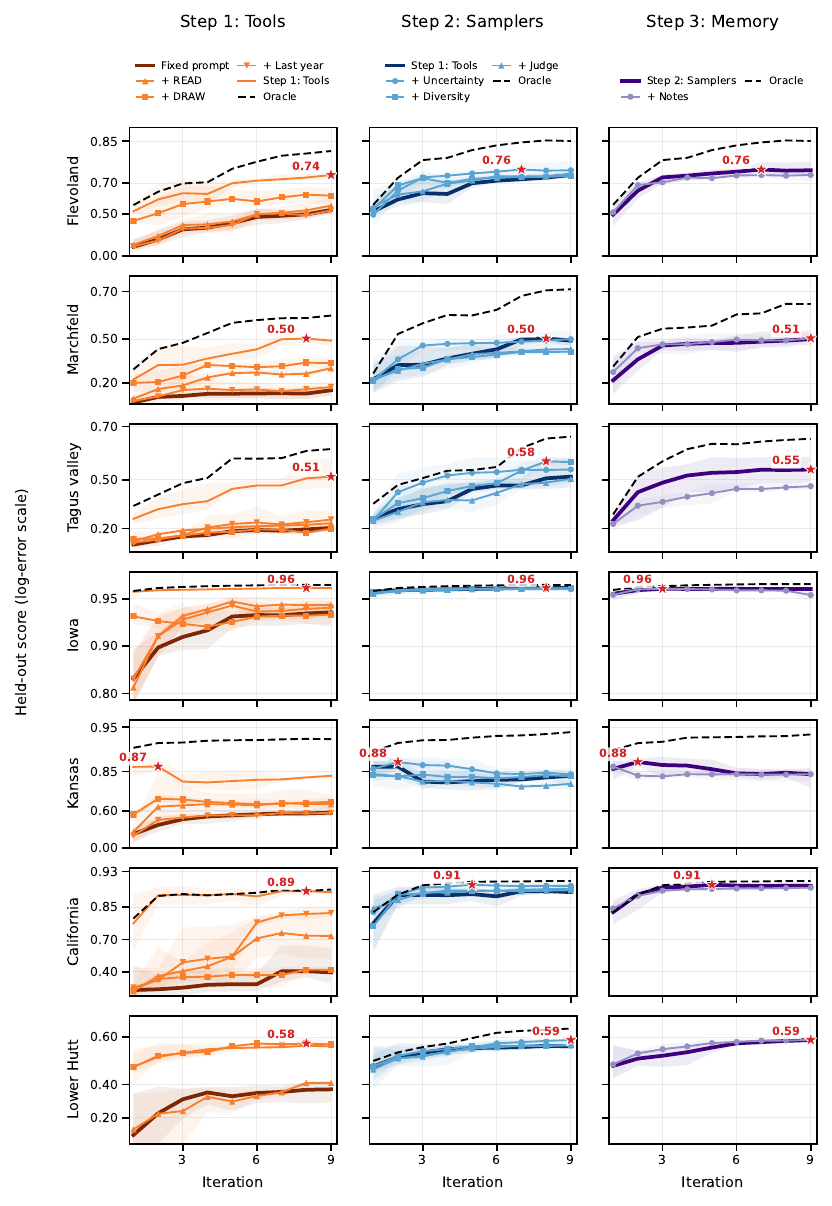}
\caption{Held-out score after each iteration for all \MapRegions{} regions with \LeadModel{}, with one column per ablation step (Tools, Samplers, Memory).
Every configuration runs 9 iterations of 12 Labeler tasks, but configurations with \texttt{DRAW} save more labels per task; Supplementary Table~\ref{tab:steps} compares configurations at 100 labels.
Lines show means across seeds, and shaded bands show ranges.
Thick lines are each step's starting configuration, marked lines add one component (in the first column, the thin unmarked line combines all three Step~1 tools), and dashed lines show the Oracle at the step's best configuration.
Red stars mark the highest mean in each panel.
Panels in a row share the vertical axis on a log-error scale ($-\log_{10}(1 - y)$) to resolve variance near the top of the range, and all panels share the horizontal axis.}
\label{fig:curves}
\end{figure}

\begin{table*}[t]
\centering
\scriptsize
\setlength{\tabcolsep}{2pt}
\resizebox{\textwidth}{!}{%
\begin{tabular}{@{}lccccccccc@{}}
\toprule
 & \multicolumn{3}{c}{CDL} & \multicolumn{3}{c}{EuroCrops} & \multicolumn{1}{c}{LINZ} & &  \\
\cmidrule(lr){2-4} \cmidrule(lr){5-7} \cmidrule(lr){8-8}
 & Iowa & Kansas & California & Flevoland & Marchfeld & Tagus valley & Lower Hutt & Mean & Change \\
\midrule
Fixed prompt & 0.94$_{\pm.01}$ & 0.58$_{\pm.05}$ & 0.39$_{\pm.19}$ & 0.53$_{\pm.03}$ & 0.14$_{\pm.05}$ & 0.20$_{\pm.03}$ & 0.37$_{\pm.05}$ & 0.45$_{\pm.02}$ & -- \\
Fixed prompt + READ & 0.95$_{\pm.02}$ & 0.66$_{\pm.16}$ & 0.72$_{\pm.37}$ & 0.56$_{\pm.16}$ & 0.32$_{\pm.05}$ & 0.24$_{\pm.08}$ & 0.41$_{\pm.02}$ & 0.55$_{\pm.03}$ & $+8.7_{\pm3.6}$ \\
Fixed prompt + DRAW & 0.93$_{\pm.04}$ & 0.68$_{\pm.04}$ & 0.34$_{\pm.40}$ & 0.59$_{\pm.20}$ & 0.33$_{\pm.03}$ & 0.18$_{\pm.14}$ & 0.54$_{\pm.07}$ & 0.51$_{\pm.03}$ & $+4.8_{\pm6.8}$ \\
Fixed prompt + Last year & 0.94$_{\pm.02}$ & 0.58$_{\pm.07}$ & 0.83$_{\pm.05}$ & 0.53$_{\pm.10}$ & 0.16$_{\pm.17}$ & 0.27$_{\pm.13}$ & -- & 0.55$_{\pm.02}$ & $+7.6_{\pm5.3}$ \\
\addlinespace
Step 1: Tools & \textbf{0.96}$_{\pm.00}$ & 0.81$_{\pm.08}$ & 0.88$_{\pm.06}$ & 0.64$_{\pm.16}$ & 0.39$_{\pm.14}$ & 0.37$_{\pm.19}$ & 0.54$_{\pm.07}$ & 0.66$_{\pm.02}$ & $+19.1_{\pm4.1}$ \\
Step 1 + Uncertainty & \textbf{0.96}$_{\pm.00}$ & \textbf{0.87}$_{\pm.03}$ & \textbf{0.89}$_{\pm.03}$ & 0.71$_{\pm.06}$ & \textbf{0.47}$_{\pm.03}$ & \textbf{0.49}$_{\pm.10}$ & 0.53$_{\pm.04}$ & \textbf{0.70}$_{\pm.01}$ & $+4.7_{\pm1.9}$ \\
Step 1 + Diversity & \textbf{0.96}$_{\pm.00}$ & 0.84$_{\pm.12}$ & \textbf{0.89}$_{\pm.03}$ & \textbf{0.72}$_{\pm.08}$ & 0.38$_{\pm.08}$ & 0.44$_{\pm.05}$ & \textbf{0.55}$_{\pm.05}$ & 0.68$_{\pm.01}$ & $+2.7_{\pm2.1}$ \\
Step 1 + Judge & \textbf{0.96}$_{\pm.00}$ & 0.81$_{\pm.08}$ & 0.88$_{\pm.06}$ & 0.66$_{\pm.14}$ & 0.38$_{\pm.18}$ & 0.38$_{\pm.18}$ & 0.53$_{\pm.06}$ & 0.65$_{\pm.02}$ & $-0.1_{\pm2.6}$ \\
\addlinespace
Step 2 + Notes & \textbf{0.96}$_{\pm.00}$ & 0.83$_{\pm.03}$ & 0.88$_{\pm.01}$ & 0.70$_{\pm.02}$ & \textbf{0.47}$_{\pm.11}$ & 0.38$_{\pm.09}$ & \textbf{0.55}$_{\pm.05}$ & 0.68$_{\pm.01}$ & $-2.0_{\pm1.8}$ \\
Oracle & 0.96$_{\pm.00}$ & 0.93$_{\pm.01}$ & 0.88$_{\pm.03}$ & 0.78$_{\pm.05}$ & 0.58$_{\pm.07}$ & 0.58$_{\pm.09}$ & 0.56$_{\pm.04}$ & 0.75$_{\pm.01}$ & -- \\
\midrule
Final configuration & 0.96$_{\pm.00}$ & 0.84$_{\pm.05}$ & 0.90$_{\pm.01}$ & 0.76$_{\pm.03}$ & 0.50$_{\pm.04}$ & 0.55$_{\pm.05}$ & 0.59$_{\pm.01}$ & 0.73$_{\pm.01}$ & -- \\
Oracle, full run & 0.96$_{\pm.00}$ & 0.94$_{\pm.00}$ & 0.91$_{\pm.00}$ & 0.85$_{\pm.02}$ & 0.71$_{\pm.03}$ & 0.66$_{\pm.04}$ & 0.63$_{\pm.01}$ & 0.81$_{\pm.01}$ & -- \\
\bottomrule
\end{tabular}}
\caption{Staged ablation results across all 7 mapping regions (crop macro-F1; building IoU for Lower Hutt).
Rows compare configurations at the 100-label budget, except the bottom two rows which report the final configuration and its Oracle after all 9 iterations.
Step~1 keeps \texttt{READ}, \texttt{DRAW}, Last year; Step~2 adds Uncertainty; Step~3 tests Notes and does not keep them, so the final configuration is Step~2.
Change gives the mean paired gain (in points) over the row's base configuration (``Fixed prompt + Last year'' averages over the 6 crop regions, where ``Fixed prompt'' averages 0.46); subscripts are 95 percent $t$-interval half-widths over seeds, bold marks the best 100-label ablation value per column, and dashes mark inapplicable entries.}
\label{tab:steps}
\end{table*}

\begin{table}[t]
\centering
\scriptsize
\setlength{\tabcolsep}{3pt}
\begin{tabular}[t]{@{}llrr@{}}
\toprule
Region & Class & Fixed prompt & Final \\
\midrule
Flevoland & potatoes & .69$_{\pm.08}$ & .83$_{\pm.03}$ \\
 & winter wheat & .80$_{\pm.06}$ & .88$_{\pm.04}$ \\
 & temporary grassland & .75$_{\pm.17}$ & .87$_{\pm.02}$ \\
 & onions & .66$_{\pm.11}$ & .87$_{\pm.03}$ \\
 & sugar beet & .68$_{\pm.12}$ & .82$_{\pm.04}$ \\
 & tulips & .43$_{\pm.16}$ & .92$_{\pm.01}$ \\
 & carrots & .18$_{\pm.21}$ & .53$_{\pm.03}$ \\
 & silage maize & .53$_{\pm.21}$ & .86$_{\pm.02}$ \\
 & permanent grassland & .07$_{\pm.07}$ & .23$_{\pm.15}$ \\
\addlinespace
Kansas & winter wheat & .80$_{\pm.08}$ & .87$_{\pm.01}$ \\
 & corn & .90$_{\pm.03}$ & .95$_{\pm.00}$ \\
 & sorghum & .59$_{\pm.02}$ & .76$_{\pm.06}$ \\
 & soybean & .05$_{\pm.11}$ & .77$_{\pm.13}$ \\
\addlinespace
California & almonds & .42$_{\pm.12}$ & .84$_{\pm.02}$ \\
 & grapes & .13$_{\pm.36}$ & .95$_{\pm.00}$ \\
 & alfalfa & .64$_{\pm.28}$ & .93$_{\pm.00}$ \\
\addlinespace
Lower Hutt & building & .54$_{\pm.06}$ & .74$_{\pm.01}$ \\
\bottomrule
\end{tabular}
\hspace{1.5em}
\begin{tabular}[t]{@{}llrr@{}}
\toprule
Region & Class & Fixed prompt & Final \\
\midrule
Marchfeld & winter wheat & .26$_{\pm.15}$ & .74$_{\pm.02}$ \\
 & grain maize & .29$_{\pm.25}$ & .49$_{\pm.23}$ \\
 & winter barley & .06$_{\pm.05}$ & .38$_{\pm.09}$ \\
 & soybean & .04$_{\pm.04}$ & .60$_{\pm.13}$ \\
 & sunflower & .05$_{\pm.13}$ & .41$_{\pm.12}$ \\
 & sugar beet & .26$_{\pm.43}$ & .88$_{\pm.07}$ \\
 & winter durum wheat & .00$_{\pm.00}$ & .00$_{\pm.00}$ \\
\addlinespace
Tagus valley & grain maize & .75$_{\pm.09}$ & .69$_{\pm.07}$ \\
 & vineyards & .24$_{\pm.14}$ & .84$_{\pm.01}$ \\
 & tomato & .36$_{\pm.17}$ & .28$_{\pm.20}$ \\
 & olives & .00$_{\pm.00}$ & .75$_{\pm.01}$ \\
 & permanent grassland & .23$_{\pm.05}$ & .48$_{\pm.01}$ \\
 & nut trees & .00$_{\pm.00}$ & .89$_{\pm.04}$ \\
 & temporary grassland & .00$_{\pm.00}$ & .06$_{\pm.03}$ \\
 & wooded pasture & .06$_{\pm.04}$ & .38$_{\pm.43}$ \\
\addlinespace
Iowa & corn & .94$_{\pm.02}$ & .96$_{\pm.00}$ \\
 & soybean & .94$_{\pm.00}$ & .96$_{\pm.00}$ \\
\bottomrule
\end{tabular}
\caption{Held-out F1 of each scored class in the maps of Fixed prompt and of the final
configuration.
Means over seeds, with the half-width of the 95 percent t-interval as a subscript.}
\label{tab:per_class}
\end{table}

\section{Kenya case study}
\label{sec:supp-kenya}

We acquired Sentinel-2 Level-2A imagery for January through September 2026 from Microsoft Planetary Computer, built 20 biweekly median mosaics, and took their median within each calendar month.
Each monthly mosaic contains 12 bands (B01--B09, B8A, B11, and B12) on a 10~m grid in UTM zone 37S (EPSG:32737), with the 1,000-unit radiometric offset removed, valid values clipped to 1--10,000, and zero reserved for missing data.

For the Encoder, we divided the imagery into 0.05-degree cells and ran \texttt{OlmoEarth-v1\_2-Tiny} over overlapping 32 by 32 pixel windows (4-pixel overlap) normalized with the pretrained model's constants.
We averaged its outputs over the months and band groups and stitched the window outputs into an embedding raster for each tile.
DIRA fetched cells on demand into bounded local caches, so labeling, feedback, and inference shared the same imagery and features.

The Trainer was a Random Forest with 300 trees, the square root of the feature count at each split, unrestricted depth, and a minimum leaf size of one.
The Judge reviewed four map-and-image views every three iterations, a Mistake Sampler revisited high-confidence training disagreements, and the Uncertainty Sampler sampled equally across predicted classes while spacing new locations apart; Labelers also had access to Notes, prior-season Sentinel-2 practice sites from 2023 WorldCereal, and web search.
Labelers could abstain when they could not label a location.
Below the 300-tile cap, DIRA selected new tiles at random; at the cap, it replaced up to 30 tiles dominated by a single predicted class with previously unmapped tiles.
When estimating county maize areas, we correct pixel areas for the projection's scale factor.

\section{LINZ Lower Hutt building footprint studies}
\label{sec:supp-linz}

The LINZ Lower Hutt label study tests direct polygon extraction in \texttt{DRAW} mode at \texttt{high} reasoning effort with web search disabled.
We evaluate \LinzTiles{} aerial RGB tiles ($128~\mathrm{m} \times 128~\mathrm{m}$ at $0.3~\mathrm{m}$ resolution), split into \LinzStratumTiles{} sparse, \LinzStratumTiles{} medium-density, and \LinzStratumTiles{} dense tiles, containing \LinzRefBuildings{} reference footprints from the official LINZ NZ Building Outlines dataset~\citep{linzimagery,linzoutlines}.
Each of the seven evaluated VLMs ran \LinzSeeds{} independent seeds on the same tile set and written brief.
Supplementary Table~\ref{tab:linz-buildings-supp} reports 95 percent tile-level bootstrap interval half-widths (2,000 draws over tiles), alongside average precision by building footprint area, pooled \mbox{F1@0.5} by urban density stratum, matched-polygon vertex-count similarity (N-ratio, $1 - |V_{\mathrm{pred}} - V_{\mathrm{ref}}| / (V_{\mathrm{pred}} + V_{\mathrm{ref}})$), and matched-polygon vertex ratios ($V_{\mathrm{pred}} / V_{\mathrm{ref}}$).

\begin{table}[!htbp]
\centering
\scriptsize
\setlength{\tabcolsep}{3pt}
\textbf{Panel A: 3-seed means with 95\% tile-bootstrap intervals}\\[3pt]
\begin{tabular}{@{}lrrrrrr@{}}
\toprule
Model & F1@0.5 & AP$_{50}$ & AP$_{75}$ & AP & Boundary IoU & PoLiS (m) \\
\midrule
GPT-6.2 Astra & 0.814$_{\pm.015}$ & \textbf{0.755}$_{\pm.023}$ & \textbf{0.584}$_{\pm.029}$ & \textbf{0.518}$_{\pm.023}$ & \textbf{0.491}$_{\pm.013}$ & \textbf{0.398}$_{\pm.018}$ \\
GPT-6.2 Sol & 0.816$_{\pm.016}$ & \textbf{0.755}$_{\pm.024}$ & 0.567$_{\pm.033}$ & 0.495$_{\pm.024}$ & 0.451$_{\pm.013}$ & 0.446$_{\pm.020}$ \\
Gemini 4 Argon & \textbf{0.817}$_{\pm.015}$ & 0.741$_{\pm.022}$ & 0.487$_{\pm.034}$ & 0.455$_{\pm.023}$ & 0.431$_{\pm.013}$ & 0.451$_{\pm.019}$ \\
Claude Opus 5.5 & 0.769$_{\pm.016}$ & 0.726$_{\pm.022}$ & 0.336$_{\pm.027}$ & 0.367$_{\pm.015}$ & 0.278$_{\pm.008}$ & 0.738$_{\pm.025}$ \\
Claude Sonnet 5.5 & 0.757$_{\pm.018}$ & 0.651$_{\pm.024}$ & 0.165$_{\pm.022}$ & 0.279$_{\pm.015}$ & 0.213$_{\pm.008}$ & 0.965$_{\pm.030}$ \\
Claude Haiku 5.5 & 0.674$_{\pm.022}$ & 0.545$_{\pm.032}$ & 0.140$_{\pm.023}$ & 0.228$_{\pm.019}$ & 0.217$_{\pm.010}$ & 0.985$_{\pm.043}$ \\
GPT-6 Luna & 0.471$_{\pm.028}$ & 0.278$_{\pm.032}$ & 0.012$_{\pm.004}$ & 0.068$_{\pm.010}$ & 0.146$_{\pm.008}$ & 1.342$_{\pm.040}$ \\
\bottomrule
\end{tabular}
\par\medskip
\footnotesize
\setlength{\tabcolsep}{3.5pt}
\textbf{Panel B: Breakdown by building area, tile density stratum, and polygon ratios}\\[3pt]
\begin{tabular}{@{}lrrrrrrrr@{}}
\toprule
& \multicolumn{3}{c}{AP by building area (m$^2$)} & \multicolumn{3}{c}{Pooled F1@0.5 by density} & \multicolumn{2}{c}{Geometry ratios} \\
\cmidrule(lr){2-4} \cmidrule(lr){5-7} \cmidrule(l){8-9}
Model & $<$50 & 50--200 & $>$200 & Sparse & Mid & Dense & N-ratio & Vertex \\
\midrule
GPT-6.2 Astra & \textbf{0.356}$_{\pm.028}$ & \textbf{0.624}$_{\pm.026}$ & \textbf{0.624}$_{\pm.056}$ & 0.773$_{\pm.060}$ & 0.782$_{\pm.030}$ & 0.827$_{\pm.019}$ & 0.897$_{\pm.010}$ & 1.172$_{\pm.031}$ \\
GPT-6.2 Sol & 0.330$_{\pm.029}$ & 0.608$_{\pm.028}$ & 0.608$_{\pm.050}$ & 0.765$_{\pm.060}$ & 0.786$_{\pm.032}$ & \textbf{0.831}$_{\pm.019}$ & 0.895$_{\pm.010}$ & 1.161$_{\pm.031}$ \\
Gemini 4 Argon & 0.286$_{\pm.025}$ & 0.572$_{\pm.023}$ & 0.623$_{\pm.046}$ & \textbf{0.783}$_{\pm.048}$ & \textbf{0.816}$_{\pm.031}$ & 0.820$_{\pm.017}$ & 0.910$_{\pm.007}$ & 1.109$_{\pm.021}$ \\
Claude Opus 5.5 & 0.200$_{\pm.022}$ & 0.471$_{\pm.016}$ & 0.465$_{\pm.044}$ & 0.700$_{\pm.058}$ & 0.747$_{\pm.030}$ & 0.782$_{\pm.020}$ & 0.889$_{\pm.007}$ & 0.839$_{\pm.018}$ \\
Claude Sonnet 5.5 & 0.103$_{\pm.015}$ & 0.382$_{\pm.017}$ & 0.394$_{\pm.040}$ & 0.687$_{\pm.071}$ & 0.752$_{\pm.035}$ & 0.765$_{\pm.022}$ & 0.866$_{\pm.008}$ & 0.782$_{\pm.021}$ \\
Claude Haiku 5.5 & 0.088$_{\pm.015}$ & 0.312$_{\pm.023}$ & 0.330$_{\pm.047}$ & 0.643$_{\pm.064}$ & 0.699$_{\pm.040}$ & 0.668$_{\pm.028}$ & 0.860$_{\pm.007}$ & 0.990$_{\pm.033}$ \\
GPT-6 Luna & 0.025$_{\pm.006}$ & 0.106$_{\pm.015}$ & 0.071$_{\pm.021}$ & 0.559$_{\pm.068}$ & 0.534$_{\pm.043}$ & 0.443$_{\pm.035}$ & 0.828$_{\pm.009}$ & 1.232$_{\pm.050}$ \\
\bottomrule
\end{tabular}
\caption{LINZ Lower Hutt intervals and breakdowns by building size and density (150 tiles, 3 seeds). Panel~A gives 3-seed means, with the half-width of the 95 percent tile-bootstrap interval (2,000 draws) as a subscript. Panel~B gives COCO AP by footprint area ($<$50\,m$^2$: 827; 50--200\,m$^2$: 1,141; $>$200\,m$^2$: 179), pooled F1@0.5 per 50-tile density stratum, matched-polygon vertex-count similarity (N-ratio, $1 - |V_{\mathrm{pred}} - V_{\mathrm{ref}}| / (V_{\mathrm{pred}} + V_{\mathrm{ref}})$), and matched-polygon vertex ratio ($V_{\mathrm{pred}} / V_{\mathrm{ref}}$), with the half-width of the 95 percent tile-bootstrap interval (2,000 draws) as a subscript; for the density strata, each draw resamples the tiles of the stratum and averages F1 over seeds. Best performance values are in bold.}
\label{tab:linz-buildings-supp}
\end{table}

For the citywide mapping campaigns, we divide a $\LinzMapBoxKm~\mathrm{km} \times \LinzMapBoxKm~\mathrm{km}$ region of the 2021 Lower Hutt aerial imagery~\citep{linzimagery} (EPSG:2193) into tiles of $\LinzMapTilePx \times \LinzMapTilePx$ pixels at $0.3~\mathrm{m}$ resolution.
For the evaluation split, we group the tiles into a grid of $20 \times 20$ cells.
Each cell measures $\LinzMapCellM~\mathrm{m}$ on a side and contains $5 \times 5$ tiles.
Of \LinzMapTotalCells{} cells, we hold out \LinzMapHeldCells{} ($\LinzMapHeldKmSq~\mathrm{km}^2$ of valid imagery) for evaluation against LINZ outlines~\citep{linzoutlines}.
Outside the held-out cells, \LinzMapEligibleTiles{} tiles with at least 50 percent valid imagery and no overlap with the \LinzTiles{} direct-labeling tiles are eligible for sampling.

Each round runs \LinzMapBatchTiles{} parallel GPT-6.2 Astra Labelers in \texttt{DRAW} mode at \texttt{high} effort with web search disabled and a 12-minute timeout per tile.
Completed empty tiles serve as all-background training examples; failed or timed-out jobs are excluded from training and never reassigned, though their token costs remain in all budget totals.
Pixels outside valid imagery or without completed review are masked out of the training loss.

After each round, DIRA updates a U-Net (ImageNet-initialized MobileNetV3-Large encoder; five-stage decoder of 96, 64, 32, 16, and 8 channels) on reflection-padded $352 \times 352$ tiles with random $90^\circ$ rotations and horizontal flips, cropping predictions back to $\LinzMapTilePx \times \LinzMapTilePx$.
We train with AdamW (learning rate $3 \times 10^{-4}$, weight decay 0.01, batch size 2) on masked binary cross-entropy plus soft Dice loss, warm-starting model and optimizer state each round for at least two epochs and \LinzMapMinSteps{} steps.

Citywide inference on a single V100 GPU uses sliding windows with 32-pixel overlap, 2D Hann blending (minimum weight 0.05), and a 0.5 probability threshold.
The Uncertainty Sampler ranks unlabeled tiles by the mean binary entropy of their top decile of valid pixels and enforces a minimum Chebyshev spacing of eight tiles (relaxing to four, two, and one only as needed to fill the batch), up to 15 rounds.
At stopping, we compute pooled pixel-level building IoU and F1 over all valid pixels in the \LinzMapHeldCells{} held-out cells.

\section{Sen1Floods11 flood delineation study}
\label{sec:supp-sen1floods11}

The Sen1Floods11 study evaluates direct multi-sensor water delineation in \texttt{DRAW} mode at \texttt{high} effort across all \SfTotalChips{} hand-labeled test chips~\citep{bonafilia2020sen1floods11}, with web search disabled, a 15-minute timeout, and up to three attempts per chip.
We exclude one all-nodata chip (\SfExcluded{}), leaving \SfChips{} dispatched chips across \SfEvents{} flood events and \SfSeeds{} seeds per model; one additional chip with only indeterminate reference pixels (\SfUnscored{}) has zero valid evaluation pixels, leaving \SfScoredChips{} scored chips.
We render each chip in its native UTM projection and rasterize submitted polygons onto the $10~\mathrm{m}$ grid with indeterminate reference pixels masked out.
Chips left unlabeled after three timeouts count as predicting no water (2 of 267 chip-runs each for GPT-6.2 Astra and Gemini 4 Argon; 0 for all other models).
Supplementary Table~\ref{tab:sen1floods11-water-supp} reports mean 95 percent chip-bootstrap interval half-widths and per-event Pooled IoU across all \SfEvents{} flood regions.

\begin{table}[!htbp]
\centering
\scriptsize
\setlength{\tabcolsep}{3pt}
\textbf{Panel A: 3-seed means with 95\% chip-bootstrap intervals, and timed-out chip-runs}\\[3pt]
\begin{tabular}{@{}lrrrrrr@{}}
\toprule
Model & Pooled IoU & Mean chip IoU & F1 & Precision & Recall & Timeouts \\
\midrule
GPT-6.2 Astra & \textbf{0.766}$_{\pm.088}$ & \textbf{0.561}$_{\pm.060}$ & \textbf{0.868}$_{\pm.057}$ & 0.905$_{\pm.043}$ & \textbf{0.833}$_{\pm.088}$ & 2 \\
GPT-6.2 Sol & 0.720$_{\pm.106}$ & 0.528$_{\pm.059}$ & 0.837$_{\pm.073}$ & \textbf{0.912}$_{\pm.039}$ & 0.773$_{\pm.108}$ & 0 \\
Gemini 4 Argon & 0.672$_{\pm.104}$ & 0.469$_{\pm.062}$ & 0.804$_{\pm.076}$ & 0.881$_{\pm.046}$ & 0.739$_{\pm.108}$ & 2 \\
Claude Opus 5.5 & 0.655$_{\pm.098}$ & 0.408$_{\pm.063}$ & 0.791$_{\pm.073}$ & 0.839$_{\pm.054}$ & 0.749$_{\pm.104}$ & 0 \\
Claude Sonnet 5.5 & 0.535$_{\pm.130}$ & 0.300$_{\pm.062}$ & 0.697$_{\pm.112}$ & 0.806$_{\pm.087}$ & 0.614$_{\pm.143}$ & 0 \\
Claude Haiku 5.5 & 0.498$_{\pm.136}$ & 0.304$_{\pm.063}$ & 0.665$_{\pm.123}$ & 0.862$_{\pm.067}$ & 0.542$_{\pm.147}$ & 0 \\
GPT-6 Luna & 0.440$_{\pm.135}$ & 0.219$_{\pm.053}$ & 0.611$_{\pm.132}$ & 0.781$_{\pm.093}$ & 0.502$_{\pm.150}$ & 0 \\
\bottomrule
\end{tabular}
\par\medskip
\scriptsize
\setlength{\tabcolsep}{3.5pt}
\textbf{Panel B: Per-event 3-seed mean Pooled IoU across the 10 Sen1Floods11 test events}\\[3pt]
\begin{tabular}{@{}lrrrrrrrrr@{}}
\toprule
Event & $n$ & Water & Astra & Sol & Argon & Opus & Sonnet & Haiku & Luna \\
\midrule
Sri Lanka & 9 & 18.7\% & \textbf{0.912} & 0.906 & 0.907 & 0.876 & 0.748 & 0.891 & 0.853 \\
Nigeria & 4 & 16.6\% & \textbf{0.876} & 0.874 & 0.856 & 0.833 & 0.805 & 0.330 & 0.585 \\
Mekong & 6 & 14.5\% & \textbf{0.872} & 0.846 & 0.809 & 0.747 & 0.652 & 0.525 & 0.590 \\
India & 14 & 21.3\% & \textbf{0.857} & 0.792 & 0.689 & 0.714 & 0.610 & 0.590 & 0.470 \\
Spain & 6 & 23.8\% & \textbf{0.757} & 0.673 & 0.612 & 0.607 & 0.268 & 0.257 & 0.229 \\
Somalia & 6 & 6.5\% & \textbf{0.705} & 0.654 & 0.462 & 0.588 & 0.446 & 0.379 & 0.171 \\
USA & 14 & 3.1\% & \textbf{0.687} & 0.679 & 0.668 & 0.551 & 0.436 & 0.464 & 0.305 \\
Paraguay & 13 & 5.9\% & \textbf{0.681} & 0.677 & 0.603 & 0.510 & 0.449 & 0.469 & 0.260 \\
Ghana & 10 & 8.0\% & \textbf{0.591} & 0.553 & 0.553 & 0.548 & 0.547 & 0.388 & 0.456 \\
Pakistan & 6 & 18.0\% & \textbf{0.349} & 0.229 & 0.298 & 0.262 & 0.138 & 0.142 & 0.106 \\
\bottomrule
\end{tabular}
\caption{Sen1Floods11 intervals and per-event Pooled IoU (88 scored chips of 89 dispatched, 3 seeds). Panel~A gives 3-seed means, with the half-width of the mean 95 percent chip-bootstrap interval as a subscript, and chip-runs (out of 267) that timed out after 3 attempts and scored as no water. Panel~B gives 3-seed mean Pooled IoU by flood event alongside chip count ($n$) and reference water share. Best performance values are in bold.}
\label{tab:sen1floods11-water-supp}
\end{table}

\FloatBarrier
\end{document}